\documentclass{ws-vjcs}

\usepackage[T1]{fontenc}
\usepackage{lmodern}
\usepackage[utf8]{inputenc}
\usepackage{graphicx}
\usepackage{amssymb}
\usepackage{algpseudocode}
\usepackage{booktabs}
\usepackage{multirow}
\usepackage{array}
\usepackage{adjustbox}
\usepackage{xcolor}
\usepackage{tikz}
\usetikzlibrary{arrows.meta,positioning,fit,calc,backgrounds,shapes.geometric}
\usepackage{pgfplots}
\pgfplotsset{compat=1.18}
\usepackage{url}
\usepackage{cite}
\usepackage[hidelinks,hypertexnames=false]{hyperref}

\definecolor{cbase}{HTML}{0072B2}
\definecolor{cmacam}{HTML}{D55E00}
\definecolor{crrr}{HTML}{009E73}
\definecolor{cseg}{HTML}{CC79A7}
\definecolor{cgray}{HTML}{8C8C8C}
\definecolor{cbox}{HTML}{E69F00}

\newcommand{\fittable}[1]{\adjustbox{max width=\textwidth}{#1}}

\makeatletter\def\wsdraftnote{}\makeatother

\newcommand{\macam}{MA-CAM}
\newcommand{\pp}{\,pp}
\newcommand{\pmsd}[2]{#1\,$\pm$\,#2}

\begin{document}

\markboth{H. A. Vu}{Mask-Aligned CAM for Brain Tumor MRI}

\catchline{0}{0}{0000}{}{}

\title{Mask-Aligned Class Activation Maps for Brain Tumor MRI:\\
A Controlled Evaluation of Localization,\\
Annotation Cost, and Reliability}

\author{Ha Anh Vu\footnote{Corresponding author. E-mail: \href{mailto:AnhVH54@fe.edu.vn}{AnhVH54@fe.edu.vn}. ORCID: \href{https://orcid.org/0009-0002-4921-9823}{0009-0002-4921-9823}.}}

\address{FPT University, Ho Chi Minh City, Vietnam}

\maketitle

\pub{Received (Day Month Year)}{Revised (Day Month Year)}

\begin{abstract}
Brain tumor classifiers trained on the Figshare MRI dataset often report near-perfect accuracy, yet few check where the models look or whether patients overlap between training and test sets. Under patient-wise cross-validation, we evaluate Mask-Aligned CAM (MA-CAM), an energy loss that aligns the class activation map with the dilated tumor mask during training. On MobileNetV3-Large, MA-CAM raised the Pointing Game from 42.4\% to 80.6\% (chance 6.4\%, ceiling 95.1\%) with non-inferior Macro-F1. Masks for 10\% of patients retained 90\% of this gain, bounding boxes all of it, and shifted masks reversed it. Behavioral evidence was weaker: deleting tumor cores lowered confidence only 2.4 points more than for the Baseline, and explanation features did not improve abstention. An overlap audit found that 88.9\% of the hash-filtered tumor images of a Kaggle set are copies of Figshare slices; on 373 leakage-free images, MA-CAM raised accuracy from 70.3\% to 77.2\%.

\keywords{Brain tumor classification; explanation-guided learning; class activation map; MRI; annotation efficiency; data leakage.}
\end{abstract}

\section{Introduction}
\label{sec:intro}

Meningioma, glioma and pituitary tumors differ in prognosis and treatment, and contrast-enhanced T1-weighted MRI is usually the first examination that distinguishes them. Automatic classification of these three tumor types has become a standard benchmark for medical image analysis, largely because of the Figshare dataset of Cheng et~al.\cite{cheng2015enhanced,figshare}, which provides 3,064 slices from 233 patients together with a tumor mask for every slice. Many studies on this dataset report accuracies between 97\% and nearly 100\%, but their abstracts seldom state whether slices of the same patient can appear in both the training and the test set\cite{pernas2021deep,amou2022novel,vimala2023detection,islam2023transfer,nassar2023robust,celik2024enhancing,zahoor2024brain,ullah2024brain,afroj2025mobdensenet,banerjee2025pyramidal,pant2026globallocal,hindi2026hippo,balamurugan2026self}.

This detail has a large effect on the reported numbers. In brain MRI, splitting at the slice level rather than at the subject level raised accuracy by 29 to 55 percentage points (pp)\cite{yags2021effect}, and data leakage of this kind has been documented across many fields that use machine learning\cite{kapoor2023leakage}. On Figshare, an image-level split adds 5--9\pp{}, and the training recipe alone can move accuracy by 4.7\pp{}\cite{akter2026tumour}. Studies that do split by patient report values ranging from 85.90\% slice accuracy to 99.4\% patient-level accuracy\cite{asiri2026brain,chhetri2026optimizing,zaidan2026classification}, so differences between methods are often smaller than differences between protocols.

A second difficulty concerns explanations. Many Figshare studies present Grad-CAM, Grad-CAM++ or SHAP maps as evidence that the classifier is trustworthy\cite{vo2024enhancing,hosny2024explainable,rahman2024gliomacnn,abdelaziz2025high,haque2025explainable}. Saliency maps, however, can fail parameter-randomization checks\cite{adebayo2018sanity} and localization benchmarks\cite{arun2021assessing,saporta2022benchmarking}, and a plausible-looking map can coexist with shortcuts that break when the data come from another hospital\cite{geirhos2020shortcut,zech2018variable,degrave2021ai}. On Figshare itself, classifiers retained 80--86\% accuracy after the tumor had been inpainted\cite{akter2026tumour}, which suggests that the image context carries much of the class information.

Explanation-guided learning (EGL) addresses this problem during training by supervising attributions with spatial annotations\cite{gao2024going,ross2017right,li2018tell,rieger2019interpretations,selvaraju2019taking,rao2023studying,figueroa2022interpretable,itzhak2025localization,faruqui2026learning}. Whether such supervision changes what the model actually relies on is disputed. On medical images, corrected attributions did not correspond strongly to better generalization\cite{viviano2021saliency}, and in a controlled benchmark attribution constraints mainly improved plausibility\cite{dembinsky2026right}. Claims about EGL therefore need behavioral tests and controls trained with the same recipe, not only better-looking maps.

This paper studies Mask-Aligned CAM (\macam{}), arguably the simplest EGL loss for a classifier that ends in global average pooling\cite{zhou2016learning}. For such a classifier, the class activation map (CAM) is a linear projection of the last feature tensor and can be optimized directly. \macam{} penalizes the share of positive true-class CAM energy that falls outside the dilated tumor mask. This is the Energy loss of Rao et~al.\cite{rao2023studying} applied to the CAM, and the mask is not needed at inference. We do not claim the loss as new. The study is an evaluation: its hypotheses were fixed in a dated analysis plan, and every analysis added later is labeled post hoc (Sec.~\ref{sec:stats}). Four research questions guided it:
\begin{itemlist}
\item \textbf{RQ1 (Localization):} Does \macam{} align CAMs with the tumor without loss of accuracy?
\item \textbf{RQ2 (Faithfulness):} Do the aligned maps reflect what the model relies on, as judged by causal deletions and sanity checks?
\item \textbf{RQ3 (Reliability):} Do explanation features improve selective abstention beyond softmax confidence?
\item \textbf{RQ4 (Deployment):} Can the pipeline run in real time on a CPU with FP16 or INT8 weights?
\end{itemlist}

The study makes four contributions. (i) It compares \macam{} under one training recipe and a patient-wise protocol with a Baseline, input-gradient guidance (RRR), a Deep Ensemble and a multi-task segmentation model, and it scores every map against chance, a class-location prior and the ceiling of an $8\times8$ map. (ii) It measures the annotation budget with nested patient subsets, bounding boxes and a shifted-mask negative control. (iii) It tests faithfulness with causal deletions, each paired with a background control of the same shape and area. (iv) It reports an overlap audit showing that most hash-filtered tumor images of a widely used Kaggle collection\cite{nickparvar_brain_tumor_mri} are flipped copies of Figshare slices.

The main findings can be summarized as follows. \macam{} nearly doubled the CAM Pointing Game (from 42.4\% to 80.6\% on MobileNetV3-Large; chance 6.4\%, ceiling 95.1\%) with non-inferior Macro-F1, and masks for 10\% of the patients or bounding boxes preserved most of this gain. The behavioral evidence is weaker. Deleting the tumor core cost \macam{} only 2.4\pp{} more confidence than the Baseline, against a pre-specified threshold of 10\pp{}, and explanation-aware abstention did not outperform softmax confidence.

Sections~\ref{sec:related}--\ref{sec:conclusion} present related work, methods, results, discussion and conclusions.

\section{Related Work}
\label{sec:related}

\subsection{Brain tumor classification on the Figshare dataset}

The dataset was released together with a method based on tumor-region augmentation and partitioning\cite{cheng2015enhanced}. Later work has used multiscale CNNs that also segment the tumor\cite{pernas2021deep}, Bayesian-optimized CNNs\cite{amou2022novel,ullah2024brain}, hybrid and ensemble models\cite{vimala2023detection,nassar2023robust,celik2024enhancing,hosny2024explainable,haque2025explainable}, transfer learning\cite{islam2023transfer}, residual and regional CNNs\cite{zahoor2024brain}, vision transformers\cite{reddy2024fine,sowmiya2026explainable}, Mamba-based models\cite{hindi2026hippo} and capsule networks\cite{balamurugan2026self}. Lightweight designs target edge devices, for example a CNN running on a Raspberry Pi at 94.08\% accuracy\cite{hmidi2025fine} and several compact attention models\cite{rahman2024gliomacnn,appasami2025novel,memon2025brain,babar2025brain,a2026haar}.

Four recent studies state the split explicitly. Asiri et~al.\ reached 99.4\% patient-level accuracy under a patient-wise five-fold protocol\cite{asiri2026brain}, Chhetri et~al.\ reported 93.86\% under a patient-level split\cite{chhetri2026optimizing}, and Zaidan et~al.\ reported 85.90\% in five-fold cross-validation, with patient-level splitting stated for their train--test configurations\cite{zaidan2026classification}. Akter et~al.\ showed that an image-level split leaks every patient and that seven attention modules stayed within 0.63\pp{} of the plain backbone\cite{akter2026tumour}. Their mask-supervised TG-SSPANet placed the Grad-CAM++ peak on the tumor in 81\% of slices, which the authors attribute to its segmentation decoder. We follow their call for patient-wise, same-recipe evaluation and include a multi-task segmentation model as a control.

\subsection{Explanation-guided learning}

EGL steers a network by regularizing, supervising or intervening on its explanations\cite{gao2024going}. RRR penalizes input gradients outside an annotated region\cite{ross2017right}, GAIN trains attention maps end to end\cite{li2018tell}, CDEP penalizes contextual decomposition scores\cite{rieger2019interpretations}, and HINT aligns gradient-based importance with human attention\cite{selvaraju2019taking}. Rao et~al.\ compared losses, attribution methods and guidance depths on natural images, guided models with bounding boxes and with annotations for 1\% of the images, and proposed the Energy loss\cite{rao2023studying}. \macam{} is that loss applied to the CAM.

In medical imaging, Grad-CAM supervision guided an oral cancer classifier toward the lesions\cite{figueroa2022interpretable}, foreground masks regularized the attributions of a transformer\cite{itzhak2025localization}, and Grad-CAM guidance raised the share of saliency inside chest X-ray abnormalities from 0.140 to 0.625\cite{faruqui2026learning}. Two studies question what such gains mean. Viviano et~al.\ found that correcting attributions with expert masks did not correspond strongly to better generalization\cite{viviano2021saliency}. Dembinsky et~al.\ found that attribution constraints raised importance mass by up to 14\pp{} but accuracy by at most 1.6\pp{}\cite{dembinsky2026right}. For this reason we report localization, accuracy and causal deletions side by side.

Bounding boxes are much cheaper to draw than masks and approach full supervision in weakly supervised segmentation\cite{kervadec2020bounding}. To our knowledge, it has not been measured whether boxes or partial annotation suffice for explanation guidance in brain MRI, where tumors are small and the background is highly structured.

\subsection{Evaluating saliency maps}

CAM was introduced for CNNs with global average pooling\cite{zhou2016learning}. Grad-CAM\cite{selvaraju2017grad} and Grad-CAM++\cite{chattopadhay2018grad} extend it to any layer, and Integrated Gradients attributes the prediction to input pixels\cite{sundararajan2017axiomatic}. Maps are evaluated by localization against expert annotations\cite{arun2021assessing,saporta2022benchmarking}, for example with the Pointing Game\cite{zhang2018top} or its energy-based variant\cite{wang2020score}; by deletion and insertion curves\cite{petsiuk2018rise}; by retraining after feature removal\cite{hooker2019benchmark}; and by parameter randomization\cite{adebayo2018sanity}. A survey covers these metric families for medical images\cite{patricio2023explainable}. Deletion tests are sensitive to the size and the artifacts of the edit itself. We therefore pair every deletion with a background region of identical shape and area, so that a drop in probability can be attributed to the content of the region rather than to the edit.

\subsection{Calibration, selective prediction and risk control}

Temperature scaling corrects overconfidence\cite{guo2017calibration}, the maximum softmax probability (MSP) is a strong baseline for error detection\cite{hendrycks2016baseline}, selective classification abstains below a confidence threshold\cite{geifman2017selective}, and deep ensembles are a strong baseline for uncertainty estimation\cite{lakshminarayanan2016simple}. Split conformal prediction guarantees marginal coverage\cite{angelopoulos2023conformal}, conformal risk control extends the guarantee to monotone losses\cite{angelopoulos2024conformal}, and Learn-then-Test (LTT) certifies a risk level by multiple testing\cite{angelopoulos2025learn}. On Figshare, DUET-Net combines a CNN--transformer backbone with dual uncertainty estimation\cite{mozumder2026duet}.

\section{Materials and Methods}
\label{sec:methods}

\subsection{Data and preprocessing}
\label{sec:data}

The Figshare dataset\cite{cheng2015enhanced} contains 3,064 contrast-enhanced T1-weighted slices of $512\times512$ pixels from 233 patients, acquired in axial, coronal and sagittal views (708 meningioma, 1,426 glioma and 930 pituitary slices). Every slice comes with a pixel-wise tumor mask (Table~\ref{tab:datasets}).

\begin{table}[t]
\tbl{Datasets and their roles. External sets are used for inference only; nothing is trained, tuned or recalibrated on them.\label{tab:datasets}}
{\fittable{\begin{tabular}{@{}p{2.55cm}p{2.6cm}p{1.75cm}p{1.45cm}p{2.3cm}@{}}
\toprule
Dataset & Size & M / G / P & Annotation & Role \\
\midrule
Figshare \cite{figshare} & 3,064 slices, 233 patients & 708 / 1,426 / 930 & Pixel masks & Training and patient-wise 5-fold CV \\
Kaggle Nickparvar, tumor \cite{nickparvar_brain_tumor_mri} & 5,400 images; 3,355 pass pHash audit; 373 leakage-free & 250 / 80 / 43 & Label only & External classification \\
Kaggle Nickparvar, no tumor \cite{nickparvar_brain_tumor_mri}  & 1,800 images; 1,565 pass pHash audit & -- & Label only & No-tumor detection \\ 
Kaggle bounding-box set \cite{sorourmri} & 5,249 images; 1,079 pass pHash audit; 159 leakage-free & 138 / 4 / 17 & Bounding boxes & External localization \\
\bottomrule
\end{tabular}}}
\begin{tabnote}
M / G / P: meningioma / glioma / pituitary (leakage-free images for the external sets). The Figshare slices are T1-weighted contrast-enhanced; the Kaggle sets mix undocumented sequences (T1-CE, T2 and FLAIR were observed). Leakage-free: no flipped, augmented or near-duplicate copy of a Figshare slice (Table~\ref{tab:leakage}).
\end{tabnote}
\end{table}

Two properties of the data shaped the design. First, raw intensities are a shortcut. A gradient-boosting classifier that sees only five intensity statistics of the raw slice (the 0.5th, 50th and 99.5th percentiles, the maximum and the mean) reaches 71.3\% accuracy on the official folds, against a majority-class rate of 46.5\%. Each slice is therefore clipped to its own 0.5th and 99.5th percentiles and rescaled to $[0,1]$. Second, the patient identifiers (PIDs) are not fully independent. Eighteen groups of PIDs that differ only by a trailing letter (for example MR024780B and MR024780E; 42 PIDs and 811 glioma slices in total) contain near-identical slices, and 16 of these groups span more than one official fold. We call the PID without its letter suffix the \emph{PID root} and keep each root group together whenever we split data ourselves.

A head mask is computed from the normalized image by thresholding at 0.08, morphological closing, removal of components smaller than 0.5\% of the slice and hole filling. Each slice is cropped to the bounding box of the head with an 8-pixel margin, padded to a square and resized to $256\times256$ pixels. The tumor mask never guides the crop, and no tumor pixel was cut from any slice. The head mask is used only by the evaluation (chance levels, background controls and the CAM energy outside the head).

\subsection{Evaluation protocol}
\label{sec:protocol}

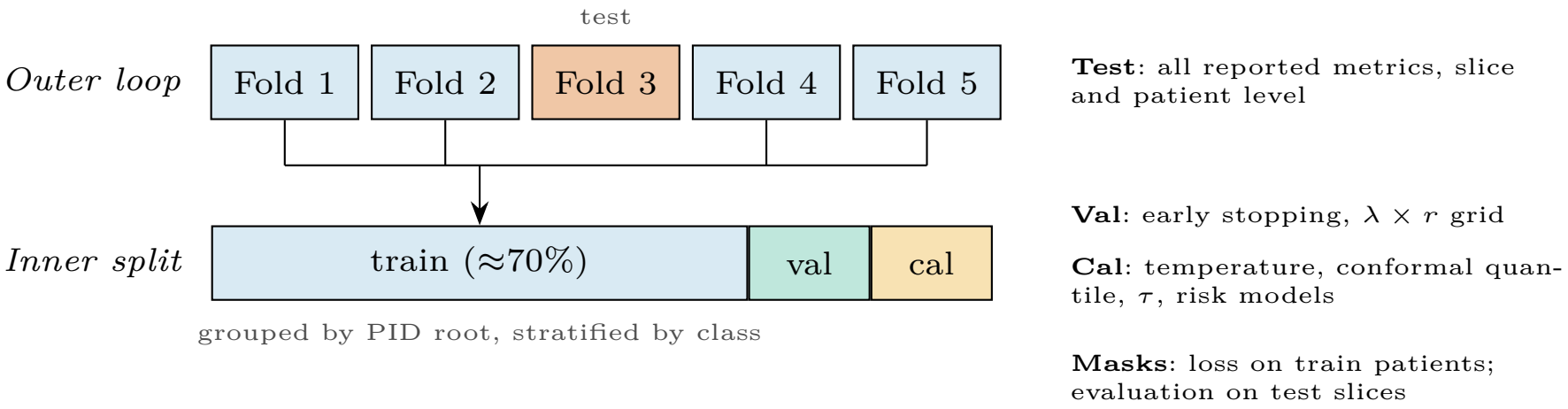
\begin{figure}[t]
\centering
\begin{tikzpicture}[
  font=\scriptsize,
  >={Stealth[length=1.8mm]},
  fold/.style={draw, minimum width=11mm, minimum height=5.5mm, inner sep=1pt},
  te/.style={fold, fill=cmacam!35},
  tr/.style={fold, fill=cbase!15},
  lbl/.style={font=\tiny, text=black!70},
  note/.style={font=\tiny, align=left, anchor=west, text width=37mm}]
  \node[anchor=east, font=\scriptsize\itshape] at (0.35,0) {Outer loop};
  \foreach \i/\s in {1/tr,2/tr,3/te,4/tr,5/tr}{
    \node[\s] (f\i) at (\i*1.2-0.2,0) {Fold \i};
  }
  \node[lbl, above=0.3mm of f3] {test};
  \foreach \i in {1,2,4,5}{ \draw (f\i.south) -- (f\i.south |- 0,-0.62); }
  \draw (f1.south |- 0,-0.62) -- (f5.south |- 0,-0.62);
  \node[anchor=east, font=\scriptsize\itshape] at (0.35,-1.35) {Inner split};
  \node[draw, fill=cbase!15, minimum width=40mm, minimum height=5.5mm, anchor=west] (trn) at (0.45,-1.35) {train ($\approx$70\%)};
  \node[draw, fill=crrr!25, minimum width=9mm, minimum height=5.5mm, right=0pt of trn] (val) {val};
  \node[draw, fill=cbox!30, minimum width=9mm, minimum height=5.5mm, right=0pt of val] (cal) {cal};
  \draw[->] (trn.north |- 0,-0.62) -- (trn.north);
  \node[lbl, below=0.5mm of trn] {grouped by PID root, stratified by class};
  \node[note] at (6.75,0)     {\textbf{Test}: all reported metrics, slice and patient level};
  \node[note] at (6.75,-1.0)  {\textbf{Val}: early stopping, $\lambda\times r$ grid};
  \node[note] at (6.75,-1.5)  {\textbf{Cal}: temperature, conformal quantile, $\tau$, risk models};
  \node[note] at (6.75,-2.2)  {\textbf{Masks}: loss on train patients; evaluation on test slices};
\end{tikzpicture}
\caption{Evaluation protocol. The outer loop uses the five patient-wise folds distributed with the dataset (\texttt{cvind.mat}). Within the four training folds, slices are split into training, validation and calibration sets by PID root, so that IDs that differ only by a letter suffix never cross a split. A sensitivity analysis redraws the outer folds by PID root as well.}
\label{fig:protocol}
\end{figure}

The outer loop uses the five patient-wise folds distributed with the dataset (\texttt{cvind.mat}; 45--48 patients and 542--679 slices per fold), so that our results can be compared with other patient-wise studies (Fig.~\ref{fig:protocol}). Within the four training folds of each outer split, slices are divided into training ($\approx$70\%), validation ($\approx$15\%) and calibration ($\approx$15\%) sets, grouped by PID root and stratified by class. The validation set drives early stopping and model selection; the calibration set is used only by the post-hoc uncertainty methods and never by training. A sensitivity analysis redraws the outer folds themselves by PID root.

Unless stated otherwise, every configuration is trained on 5 folds $\times$ 3 seeds. Seeds change the initialization of new layers, the sampler and the augmentation, not the splits. Metrics are computed on each test fold at the slice level and at the patient level, where slice probabilities are averaged per patient before the class is assigned. We report the mean over the five folds\,$\pm$\,the standard deviation (SD) of the fold means, each fold mean being averaged over seeds.

\subsection{Mask-Aligned CAM}
\label{sec:macam}

\begin{figure}[t]
\centering
\begin{tikzpicture}[
  font=\scriptsize,
  >={Stealth[length=1.8mm]},
  blk/.style={draw, rounded corners=2pt, align=center, minimum height=7.5mm, inner sep=2pt, fill=white},
  net/.style={blk, fill=cbase!12, minimum width=18mm},
  head/.style={blk, fill=cmacam!10},
  outp/.style={blk, line width=0.9pt},
  loss/.style={blk, fill=cmacam!25},
  msk/.style={blk, fill=cbox!20},
  lbl/.style={font=\tiny, text=black!70}]
  \node[blk]  (x)   at (0,0)    {Slice $x$\\$256\times256$};
  \node[net]  (s16) at (2.2,0)  {Backbone\\to stride 16};
  \node[net]  (s32) at (4.5,0)  {Backbone\\to stride 32};
  \node[head] (gap) at (6.7,0)  {GAP +\\linear $W$};
  \node[outp] (lg)  at (8.5,0)  {Logits};
  \node[loss] (ce)  at (10.1,0) {$\mathcal{L}_{\mathrm{CE}}$};
  \draw[->] (x) -- (s16);
  \draw[->] (s16) -- node[above, lbl] {$F_{16}$} (s32);
  \draw[->] (s32) -- node[above, lbl] {$F_{8}$} (gap);
  \draw[->] (gap) -- (lg);
  \draw[->] (lg) -- (ce);
  \node[msk]  (m)     at (-0.2,-1.6) {Tumor mask $M$\\(train patients)};
  \node[head] (cam16) at (2.2,-1.6) {Aux. CAM$_{16}$\\$\tilde W_y^{\top}\,\mathrm{sg}(F_{16})$};
  \node[outp, fill=cmacam!10] (cam8) at (4.5,-1.6) {CAM$_{8}$\\$W_y^{\top} F_8$};
  \draw[->] (s16) -- (cam16);
  \draw[->] (s32) -- (cam8);
  \draw[->, dashed] (gap.south) -- (6.7,-1.6) -- node[above, lbl] {$W_y$} (cam8.east);
  \node[msk]  (md)  at (1.9,-3.2) {Dilate by $r$ px,\\area-pool to grids};
  \node[loss] (al)  at (5.6,-3.2) {$\mathcal{L}_{\mathrm{align}} = \tfrac12\big[\ell(\mathrm{CAM}_{8}) + \ell(\mathrm{CAM}_{16})\big]$};
  \node[loss] (tot) at (9.75,-3.2) {$\mathcal{L} = \mathcal{L}_{\mathrm{CE}} + \lambda_t\,\mathcal{L}_{\mathrm{align}}$};
  \draw[->] (m.south) |- (md.west);
  \draw[->] (md) -- (al);
  \draw[->] (cam16.south) -- (2.2,-2.45) -| (4.1,-2.83);
  \draw[->] ([xshift=5mm]cam8.south) -- ([xshift=5mm]cam8.south |- 0,-2.83);
  \draw[->] (al) -- (tot);
  \draw[->] (ce) -- (ce |- tot.north);
  \node[lbl, anchor=north] at (5.0,-3.75) {Bold outline: outputs at inference (logits and CAM$_8$); no mask is needed.};
\end{tikzpicture}
\caption{\macam{} training. The backbone, global average pooling (GAP) and linear head $W$ form a standard CAM classifier, so the class activation map of class $y$ is the product $W_y^{\top}F_8$. An auxiliary linear head reads the stride-16 features through a stop-gradient (sg); its weights $\tilde W$ are trained by cross-entropy and frozen inside the alignment loss. $\ell(\cdot)$ is the share of positive CAM energy outside the dilated mask [Eq.~(\ref{eq:align})]. The tumor mask enters the loss only. At inference the network returns logits and CAM$_8$, the explanation evaluated throughout the paper.}
\label{fig:architecture}
\end{figure}
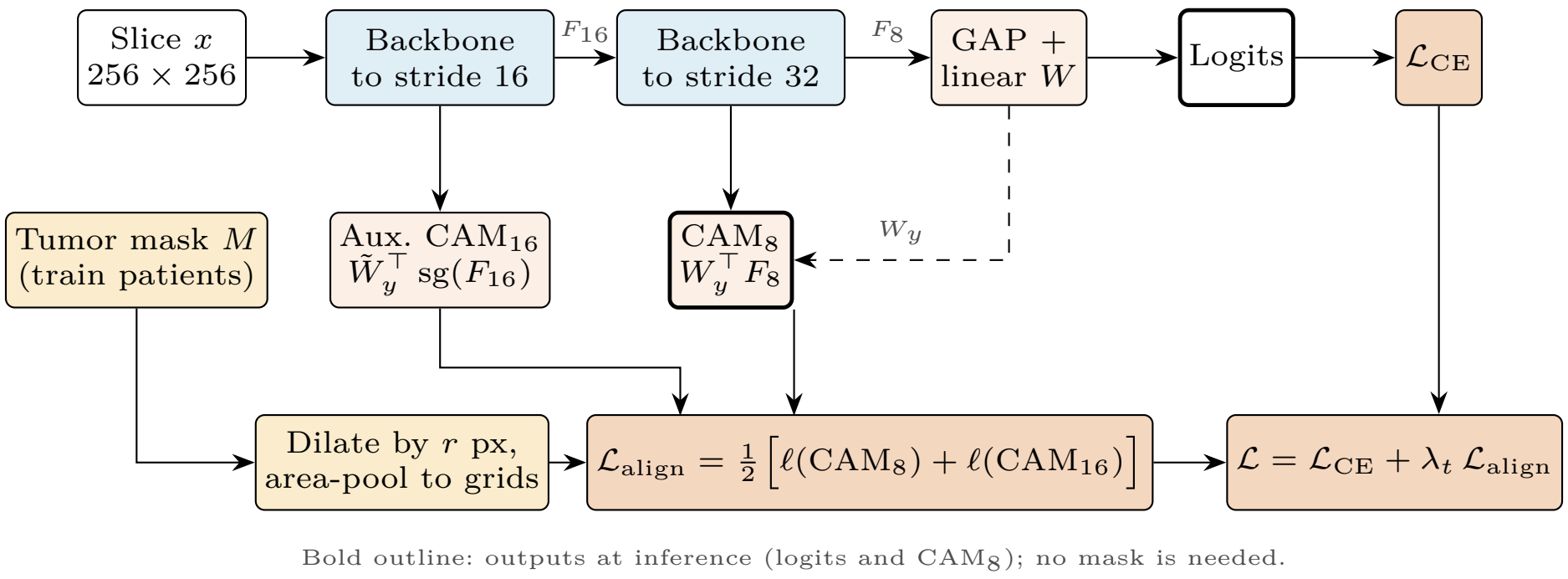

All classifiers except ablation A0 share the same head: global average pooling (GAP) of the last feature tensor $F_8\in\mathbb{R}^{C\times8\times8}$ (for a $256\times256$ input) followed by a linear layer with weights $W$ and bias $b$. For this head, the class activation map of class $y$ is exactly
\begin{equation}
\mathrm{CAM}_y(i,j) = W_y^{\top} F_8(i,j),
\label{eq:cam}
\end{equation}
and the logit of class $y$ equals the spatial mean of $\mathrm{CAM}_y$ plus $b_y$\cite{zhou2016learning}. The explanation therefore costs one matrix product and is consistent with the prediction by construction.

Let $M$ be the binary tumor mask, $D_r(M)$ its dilation by a disk of radius $r$ pixels, and $\tilde M^{(h)}$ the dilated mask area-averaged to an $h\times h$ grid, so that each grid cell holds the fraction of its area covered by $D_r(M)$. For a map $C$ on the same grid, the alignment loss is the share of positive CAM energy that lies outside the dilated tumor:
\begin{equation}
\ell\big(C,\tilde M^{(h)}\big) = 1 - \frac{\sum_{i,j} \mathrm{ReLU}\big(C(i,j)\big)\,\tilde M^{(h)}(i,j)}{\sum_{i,j} \mathrm{ReLU}\big(C(i,j)\big) + \epsilon},\qquad \epsilon=10^{-6}.
\label{eq:align}
\end{equation}
The loss equals one minus the energy-based pointing game, that is, the Energy loss of Rao et~al.\cite{rao2023studying} with a soft target. It lies in $[0,1]$, does not depend on the scale of the map and leaves negative CAM values unconstrained.

\macam{} applies Eq.~(\ref{eq:align}) at two depths (Fig.~\ref{fig:architecture}): to the $8\times8$ map of Eq.~(\ref{eq:cam}) and to a $16\times16$ map $\mathrm{CAM}^{(16)}_y=\tilde W_y^{\top}F_{16}$ produced by an auxiliary linear head on the stride-16 stage (\texttt{features[12]} of MobileNetV3-Large, \texttt{features[5]} of EfficientNet-B0 and \texttt{layer3} of ResNet-50). The auxiliary head is trained by cross-entropy on detached features, and $\tilde W$ is detached inside the alignment loss. With $\lambda=0$, the backbone therefore receives exactly the gradient of the Baseline. The objective is
\begin{equation}
\mathcal{L} = \mathcal{L}_{\mathrm{CE}} + \lambda_t\,\tfrac12\Big[\ell\big(\mathrm{CAM}^{(8)}_y,\tilde M^{(8)}\big) + \ell\big(\mathrm{CAM}^{(16)}_y,\tilde M^{(16)}\big)\Big],
\label{eq:loss}
\end{equation}
where $\lambda_t$ increases linearly from 0 to $\lambda$ over the first five epochs. Masks enter only the loss and only for training patients. The loss constrains the positive part of the true-class map; the maps of the other classes remain free. Algorithm~\ref{alg:macam} lists one training step.

\begin{algorithm}[One training step of \macam{}]
\label{alg:macam}
\begin{algorithmic}[1]
\Require mini-batch $\{(x_b,y_b,M_b,a_b)\}_{b=1}^{B}$, where $a_b=1$ if the mask of slice $b$ may be used; weight $\lambda_t$; radius $r$
\State apply one random flip, rotation, scaling and translation jointly to $x_b$ and $M_b$
\State $(F_{16},F_8)\gets\mathrm{backbone}(x_b)$;\quad $z_b\gets W\,\mathrm{GAP}(F_8)+b$
\State $z^{\mathrm{aux}}_b\gets\tilde W\,\mathrm{GAP}(\mathrm{sg}(F_{16}))+\tilde b$ \Comment{sg: stop-gradient}
\State $\mathcal{L}\gets\frac1B\sum_b\big[\mathrm{CE}(z_b,y_b)+\mathrm{CE}(z^{\mathrm{aux}}_b,y_b)\big]$ \Comment{label smoothing 0.05}
\If{$\lambda_t>0$ and $\sum_b a_b>0$}
  \State $\tilde M^{(h)}_b\gets\mathrm{AreaPool}_{h}\big(D_r(M_b)\big)$ for $h\in\{8,16\}$
  \State $C^{(8)}_b\gets W_{y_b}^{\top}F_8$;\quad $C^{(16)}_b\gets\mathrm{sg}(\tilde W_{y_b})^{\top}F_{16}$
  \State $\mathcal{L}_{\mathrm{align}}\gets\sum_b a_b\,\tfrac12\big[\ell(C^{(8)}_b,\tilde M^{(8)}_b)+\ell(C^{(16)}_b,\tilde M^{(16)}_b)\big]\big/\sum_b a_b$
  \State $\mathcal{L}\gets\mathcal{L}+\lambda_t\,\mathcal{L}_{\mathrm{align}}$
\EndIf
\State update all trainable parameters with one AdamW step on $\mathcal{L}$
\end{algorithmic}
\end{algorithm}

The flag $a_b$ is 1 for every slice except in the annotation-budget experiments (Sec.~\ref{sec:extension}). Because the mask is warped with the image and dilated afterward, the target matches the augmented slice. At inference, only the logits and $\mathrm{CAM}^{(8)}$ are needed.

$\lambda$ and $r$ were selected once, on the validation split of fold 1 with seed 0, from $\lambda\in\{0, 0.1, 0.3, 1, 3\}$ and $r\in\{0,10,20,30\}$\,px. The pre-specified rule takes the highest validation IoU@$k$ among the runs whose Macro-F1 is at most 1\pp{} below that of $\lambda=0$. It selected $\lambda=0.3$ and $r=30$\,px, and both values were frozen for all later experiments.

\subsection{Comparators and training recipe}
\label{sec:comparators}

\emph{Baselines.} Phase~1 trained five ImageNet-pretrained backbones with the CAM head: ConvNeXt-Tiny\cite{liu2022convnet}, ResNet-50\cite{he2016deep}, EfficientNet-B0\cite{tan2019efficientnet}, MobileNetV3-Large\cite{howard2019searching} (2.97\,M parameters with this head) and ShuffleNetV2\cite{ma2018shufflenet}. MobileNetV3-Large became the main backbone because it lay within the pre-specified tolerance of 3\pp{} of Macro-F1 from the best backbone at a fraction of its size; EfficientNet-B0 served as the second backbone.

\emph{RRR.} Right for the Right Reasons\cite{ross2017right} penalizes the squared input gradient of the summed log-probabilities outside the dilated mask. Its weight ($\lambda=0.01$) was chosen by the same rule from $\{0.001, 0.01, 0.1, 1\}$. Because the selection rule scores the CAM, we also report RRR on Integrated Gradients, the attribution closest to its penalty.

\emph{Deep Ensemble.} Five MobileNetV3-Large Baselines with different seeds, whose softmax outputs are averaged\cite{lakshminarayanan2016simple}.

\emph{Multi-task segmentation.} A light feature-pyramid decoder\cite{lin2017feature} predicts the tumor mask at $32\times32$ from the backbone features, trained with binary cross-entropy plus Dice loss and weight $\lambda_{\mathrm{seg}}=1$ selected by the same rule. It uses the same masks as \macam{}.

\emph{Recipe.} One training loop serves every model: AdamW\cite{loshchilov2017decoupled} (learning rate $3\times10^{-4}$, weight decay $10^{-4}$), three warm-up epochs and cosine decay over at most 60 epochs, early stopping on validation Macro-F1 with patience 10, batch size 32, label smoothing 0.05, dropout 0.2, bfloat16 mixed precision and deterministic kernels. A sampler balances classes and patients within each epoch. Augmentation applies horizontal flips ($p=0.5$), rotation ($\pm10^{\circ}$), scaling (0.9--1.1) and translation ($\pm8\%$). No hyperparameter was tuned per model, so paired differences isolate the training objective. The main comparison, the ablations and the faithfulness tests ran on one NVIDIA RTX~4090 (PyTorch 2.14, cuDNN 9.24); one run took 1.0--1.5 minutes.

\subsection{Explanation metrics and faithfulness tests}
\label{sec:xai-metrics}

The evaluated explanation is the true-class CAM, passed through ReLU and bilinearly upsampled to $256\times256$, on all test slices. \emph{IoU@$k$} binarizes the map by keeping its $k$ highest pixels, with $k$ equal to the tumor area, and computes the intersection over union with the mask. The \emph{Pointing Game} (PG)\cite{zhang2018top} scores a hit when the highest pixel of the map lies within 8 pixels of the tumor. The \emph{energy-based Pointing Game} (EBPG)\cite{wang2020score} is the share of positive map energy inside the tumor. IoU@$k$ and EBPG reward coverage of the tumor; PG asks only where the map peaks. We also score Grad-CAM\cite{selvaraju2017grad} and Grad-CAM++\cite{chattopadhay2018grad} at the stride-16 stage and Integrated Gradients\cite{sundararajan2017axiomatic} (32 steps from a black image). None of these three methods is optimized by the loss.

\begin{figure}[t]
\centering
\includegraphics[width=0.94\textwidth]{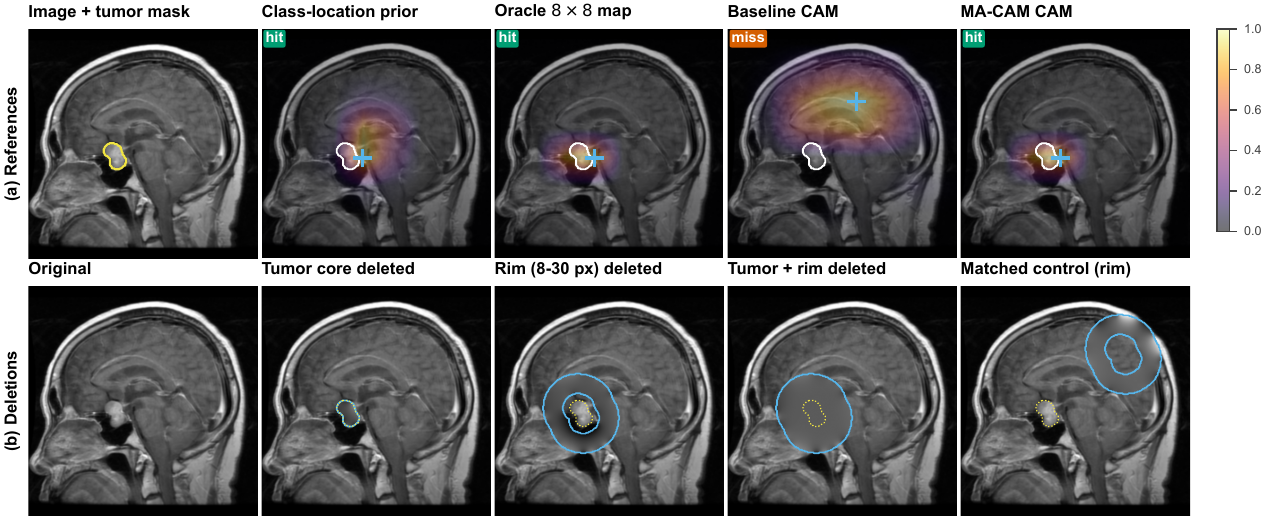}
\caption{What a CAM is compared with and what is deleted, on the pituitary test slice of Fig.~\ref{fig:cams} (fold 1). (a) Reference maps without a model (class-location prior and oracle $8\times8$ map of the true mask) next to the true-class CAMs of the Baseline and \macam{} (MobileNetV3-Large, seed 0); cross: highest pixel; hit or miss: Pointing Game. (b) Regions (blue outlines) filled by harmonic inpainting in the faithfulness test; dotted yellow: tumor. The matched control has the shape and area of the rim but lies elsewhere in the head.}
\label{fig:refsdel}
\end{figure}

Reference maps without a model put these metrics in context (post hoc; Fig.~\ref{fig:refsdel}a). They comprise the chance level of a random head pixel, a random $8\times8$ map, a central Gaussian, a class-location prior (the mean training mask of the true class, pooled to $8\times8$) and oracles that area-pool the true mask or its bounding box to the CAM grid. The oracles bound what a map of that resolution can reach; the prior shows what knowing only the usual tumor location achieves.

Faithfulness is tested by deleting a region and measuring the drop $\Delta p$ of the true-class probability. Deleted regions are filled by harmonic inpainting: the region is initialized with the mean of a 6-pixel ring around it and then relaxed by 300 Jacobi iterations of Laplace's equation, which leaves no sharp edge. We delete the tumor core, a peritumoral rim between 8 and 30 pixels from the tumor (restricted to the head), and both together (Fig.~\ref{fig:refsdel}b). Each deletion is paired with a matched background control: the same region translated to another place in the head that does not touch the tumor dilated by 8 pixels, chosen as the placement with the largest share inside the head among 400 random candidates. The control-corrected effect is the difference between the two drops. We also report deletion and insertion curves\cite{petsiuk2018rise} and a cascading parameter-randomization test\cite{adebayo2018sanity} on 64 slices. Retraining-based tests\cite{hooker2019benchmark} were not run.

\subsection{Secondary analyses}
\label{sec:uq-methods}

For RQ3, the uncertainty methods are fitted on the calibration split of each run and applied once to its test fold. They comprise temperature scaling\cite{guo2017calibration}, scored by the expected calibration error (ECE) with 15 bins; split conformal prediction\cite{angelopoulos2023conformal} at 95\% coverage; and selective prediction\cite{geifman2017selective} that abstains when the MSP\cite{hendrycks2016baseline} falls below the lowest threshold with a calibration risk of at most 2\%. The explanation-aware score is a logistic regression on three confidence features (MSP, margin and entropy) and five mask-free features of the predicted-class map: the entropy of the $8\times8$ and the $16\times16$ map, their correlation, the energy outside the head and the stability of the map under input noise. It is compared with MSP by the area under the ROC curve for failure detection (AUROC; DeLong test\cite{delong1988comparing}) and is reported next to Monte Carlo dropout\cite{gal2016dropout}. Learn-then-Test\cite{angelopoulos2025learn}, added after Phase~3, certifies $P(\text{selective risk}\leq2\%)\geq1-\delta$ with binomial $p$-values and fixed-sequence testing.

For RQ4, the models are exported to ONNX (opset 17) and converted to FP16 and to static INT8 with per-channel weights and 200 calibration slices. They are timed end to end on a laptop CPU, from a raw slice to the prediction, the CAM and the abstention decision. The pre-specified tolerance for FP16 and INT8 conversion is 0.5\pp{} of Macro-F1.

\subsection{External test and overlap audit}
\label{sec:ext-methods}

The external test used two Kaggle collections, for inference only: the Nickparvar set\cite{nickparvar_brain_tumor_mri} (5,400 tumor and 1,800 no-tumor images) and a bounding-box set\cite{sorourmri} (5,249 images, 4,438 with a tumor). The two are not independent, because 4,862 images of the box set are hash copies of Nickparvar images. Every model keeps the temperature and the thresholds fitted on Figshare, and no layer is fine-tuned.

A first audit with a perceptual hash (Hamming distance $\leq6$) and the removal of within-set duplicates reduced the tumor images to 3,355 (Nickparvar) and 1,079 (box set). Perceptual hashes are not invariant to flipping, so a stricter audit compared every remaining image, in original and flipped orientation, with every Figshare slice by normalized cross-correlation (NCC) on $64\times64$ preprocessed images. The threshold (0.884) is the 99th percentile of the maximum NCC of the no-tumor images, which cannot be Figshare slices. Images below the threshold, excluding files marked as augmented, form the leakage-free sets. Of the 159 leakage-free box images, 152 are among the 373 leakage-free Nickparvar images, so both external tests draw on one source. This analysis was defined after the leakage was found and is post hoc.

\subsection{Statistics and analysis plan}
\label{sec:stats}

Paired comparisons use the Wilcoxon signed-rank test\cite{wilcoxon1945individual} over (fold, seed) pairs, with Holm correction\cite{holm1979simple} within each pre-declared family of tests. Accuracy is also compared slice by slice with one McNemar test\cite{mcnemar1947note} per seed, because all seeds predict the same slices and cannot be pooled; patient-level intervals come from a patient bootstrap\cite{efron1979bootstrap}.

Non-inferiority (NI) in slice Macro-F1 uses a margin of $\delta=2$\pp{}, smaller than the 2.9\pp{} fold-to-fold SD of the Baseline and the 3\pp{} backbone tolerance. The margin was declared after Phase~2; it is therefore post hoc for the main comparison and pre-declared for all later experiments. The RTX~4090 tests use a one-sided 97.5\% patient-bootstrap bound\cite{piaggio2012reporting}, and the RTX~5090 tests the pre-declared one-sided 95\% $t$ bound over seed means. Claims of equivalence rest on two one-sided tests (TOST)\cite{lakens2017equivalence} with a margin of $\pm2$\pp{} of PG, declared post hoc.

Because the seeds of a fold share the same test patients, tests over (fold, seed) pairs reflect training variability more than patient sampling. We therefore re-analyzed every main comparison at the patient level (post hoc). Per-slice differences were averaged over seeds, a patient-cluster bootstrap with 10,000 resamples gave the 95\% interval, and a sign-flip permutation test over patients gave the $p$-value, with Holm correction within each GPU family.

The study followed a written four-phase analysis plan: backbone selection (Phase~1), \macam{} with its explanation and uncertainty analyses (Phase~2), ablation and error analysis (Phase~3) and CPU deployment (Phase~4). A dated amendment after Phase~2 fixed the published configuration, and three later amendments declared experiments E1--E9 before they were run. These documents are internal and time-stamped, not publicly registered, and one amendment (E6--E8) was written after interim results of E1--E3 had been seen.

\subsection{Extended validation experiments}
\label{sec:extension}

Experiments E1--E9 ran on a second GPU (NVIDIA RTX~5090, PyTorch 2.14.1). Exact reproducibility did not carry over between the two machines: retraining the fold-1, seed-0 Baseline and \macam{} changed Macro-F1 by $+0.75$ and $+4.73$\pp{}. Single runs are therefore noisy, and every E-series model is compared only with controls trained on the same GPU (Tables~\ref{tab:x5090} and~\ref{tab:e9}). All experiments use the frozen hyperparameters, 5 folds and seeds 0--4 (25 pairs) unless noted, and every model is scored by its own true-class CAM against the true mask, whatever target it was trained on.
\begin{itemlist}
\item \textbf{E1 (Replication).} MobileNetV3-Large Baseline vs.\ \macam{}, 5 folds $\times$ 10 seeds (50 pairs).
\item \textbf{E2/E8 (Annotation budget).} Masks for 1\%, 5\%, 10\%, 25\% or 50\% of the training patients. The patients are ordered once per (fold, seed) by a dedicated random generator, and each budget takes the first $\lceil pN\rceil$ of them, so smaller subsets are nested in larger ones and the training random stream is unchanged. Patients without a mask contribute only cross-entropy ($a_b=0$ in Algorithm~\ref{alg:macam}). The retained gain is $(\mathrm{PG}_p - \mathrm{PG}_0)/(\mathrm{PG}_{100} - \mathrm{PG}_0)$, with a paired bootstrap interval.
\item \textbf{E3 (Segmentation control).} The multi-task model of Sec.~\ref{sec:comparators}; the decoder is discarded at test time.
\item \textbf{E4 (ResNet-50).} Baseline vs.\ \macam{} with the auxiliary head on \texttt{layer3}.
\item \textbf{E6 (Bounding boxes).} Each mask is replaced by its filled axis-aligned box (on average $1.43\times$ the tumor area), for 100\% or 25\% of the patients.
\item \textbf{E7 (Shifted masks).} Each mask is translated, with shape and area kept, to a slice-specific place inside the head that does not touch the tumor dilated by 30 pixels. The offset is drawn from 512 candidates by a generator seeded with the slice identifier, so it is identical in every fold and seed. For 434 slices (14.2\%), no candidate lay fully inside the head without touching the dilated tumor; these slices keep the candidate with the largest share inside the head among those that do not touch the dilated tumor.
\item \textbf{E5 (Evaluation).} Grad-CAM, Grad-CAM++ and Integrated Gradients on Figshare, and accuracy, calibration and box PG on the leakage-free external sets, for all E-series models.
\item \textbf{E9 (Stronger recipe).} MobileNetV3-Large and ResNet-50 at $512\times512$ for up to 100 epochs with patience 20 (seeds 0--2), with the CAM grids, the dilation (60\,px) and the PG tolerance (16\,px) scaled by a factor of 2.
\end{itemlist}

\section{Results}
\label{sec:results}

\subsection{Backbone selection}
\label{sec:res-backbones}

\begin{table}[t]
\tbl{Phase~1: five ImageNet-pretrained backbones under one training recipe (Figshare, patient-wise 5-fold CV, mean\,$\pm$\,SD over 5 folds with 3 seeds per fold).\label{tab:backbones}}
{\fittable{\begin{tabular}{@{}lrcccc@{}}
\toprule
Backbone & Params (M) & Slice Macro-F1 (\%) & Patient Acc (\%) & ECE (\%) & Train (min) \\
\midrule
ConvNeXt-Tiny     & 27.82 & \pmsd{94.3}{2.5} & \pmsd{96.3}{3.4} & \pmsd{2.9}{0.3} & \pmsd{1.5}{0.4} \\
ResNet-50         & 23.51 & \pmsd{94.2}{2.7} & \pmsd{96.6}{3.0} & \pmsd{3.0}{0.5} & \pmsd{1.5}{0.3} \\
EfficientNet-B0   &  4.01 & \pmsd{93.9}{1.7} & \pmsd{95.0}{2.8} & \pmsd{3.0}{0.9} & \pmsd{1.3}{0.2} \\
MobileNetV3-Large &  2.97 & \pmsd{93.5}{2.9} & \pmsd{93.6}{3.9} & \pmsd{3.4}{1.5} & \pmsd{1.2}{0.2} \\
ShuffleNetV2 $\times$1.0 & 1.26 & \pmsd{92.5}{2.9} & \pmsd{94.2}{4.2} & \pmsd{3.2}{0.9} & \pmsd{1.0}{0.1} \\
\bottomrule
\end{tabular}}}
\begin{tabnote}
All differences in Macro-F1 are smaller than the fold SD. MobileNetV3-Large was selected as the main backbone because it lies within the pre-specified 3\pp{} tolerance of the best model (0.75\pp{} behind ConvNeXt-Tiny and 0.72\pp{} behind ResNet-50).
\end{tabnote}
\end{table}

The five backbones reached Macro-F1 values within 2\pp{} of each other, and every difference was smaller than the fold SD (Table~\ref{tab:backbones}). MobileNetV3-Large reached 93.5\% Macro-F1 with 2.97\,M parameters, 0.75\pp{} behind ConvNeXt-Tiny and well inside the pre-specified tolerance of 3\pp{}. These values lie clearly below the 97--100\% reported in many abstracts and within the range of other patient-wise results\cite{chhetri2026optimizing,zaidan2026classification}.

\subsection{Localization and accuracy}
\label{sec:res-main}

\begin{table}[t]
\tbl{Classification and CAM localization on the Figshare test folds (RTX~4090; mean\,$\pm$\,SD over 5 folds, 3 seeds per fold).\label{tab:main}}
{\fittable{\begin{tabular}{@{}lcccccc@{}}
\toprule
Model & \shortstack{Slice\\Macro-F1} & \shortstack{Patient\\Acc} & ECE & IoU@$k$ & \shortstack{Pointing\\Game} & EBPG \\
\midrule
Baseline (MNv3-L)  & \pmsd{93.5}{2.9} & \pmsd{93.6}{3.9} & \pmsd{3.38}{1.54} & \pmsd{19.8}{3.3} & \pmsd{42.4}{5.5} & \pmsd{11.1}{2.2} \\
\macam{} (MNv3-L)  & \pmsd{94.1}{1.9} & \pmsd{94.7}{3.7} & \pmsd{2.88}{1.32} & \pmsd{37.4}{2.0}$^*$ & \pmsd{80.6}{1.7}$^*$ & \pmsd{30.5}{1.8}$^*$ \\
RRR (MNv3-L)       & \pmsd{92.8}{3.0} & \pmsd{93.5}{4.5} & \pmsd{11.15}{7.63}$^*$ & \pmsd{20.2}{3.1} & \pmsd{47.0}{6.2} & \pmsd{7.1}{0.8}$^*$ \\
Baseline (EffB0)   & \pmsd{93.9}{1.7} & \pmsd{95.0}{2.8} & \pmsd{3.02}{0.91} & \pmsd{20.8}{2.5} & \pmsd{44.7}{4.9} & \pmsd{11.1}{1.5} \\
\macam{} (EffB0)   & \pmsd{94.4}{1.6} & \pmsd{96.3}{2.5} & \pmsd{2.56}{0.70} & \pmsd{38.9}{2.1}$^*$ & \pmsd{81.8}{1.5}$^*$ & \pmsd{30.3}{1.6}$^*$ \\
Deep Ensemble ($5\times$MNv3-L) & \pmsd{94.7}{2.4} & \pmsd{95.3}{4.2} & \pmsd{5.31}{1.39} & -- & -- & -- \\
\bottomrule
\end{tabular}}}
\begin{tabnote}
All values in \%. MNv3-L: MobileNetV3-Large; EffB0: EfficientNet-B0. $^*$Holm-adjusted Wilcoxon $p<0.05$ against the Baseline of the same backbone (15 fold\,$\times$\,seed pairs). ECE before temperature scaling. The Deep Ensemble averages five seeds per fold and has no single CAM.
\end{tabnote}
\end{table}

\macam{} moved the CAM toward the tumor on both backbones without loss of accuracy (Table~\ref{tab:main}). On MobileNetV3-Large, the Pointing Game rose from 42.4\% to 80.6\%, IoU@$k$ from 19.8\% to 37.4\% and EBPG from 11.1\% to 30.5\% (Holm $p\leq0.0098$ over 15 pairs). EfficientNet-B0 behaved in the same way, with a PG of 44.7\% for the Baseline and 81.8\% for \macam{}. Macro-F1 changed by $+0.6$ and $+0.5$\pp{}, and neither change was significant. The fold SD of the PG also fell from 5.5 to 1.7\pp{}, so the aligned maps were not only better on average but also more consistent across test patients.

\begin{table}[t]
\tbl{Localization of the trained CAMs next to reference maps (Figshare test folds).\label{tab:references}}
{\fittable{\begin{tabular}{@{}lcccccc@{}}
\toprule
 & & & & \multicolumn{3}{c}{Pointing Game by class} \\
\cmidrule(l){5-7}
Map & IoU@$k$ & PG & EBPG & Mening. & Glioma & Pituit. \\
\midrule
Chance: random head pixel & 1.8 & 6.4 & 3.4 & 6.9 & 8.3 & 3.1 \\
Random $8\times8$ map & 0.8 & 3.6 & 2.2 & 3.7 & 4.4 & 2.3 \\
Image-center map & 9.1 & 25.6 & 8.1 & 17.7 & 20.3 & 39.8 \\
Class-location prior ($8\times8$) & 10.6 & 33.0 & 9.4 & 12.0 & 31.8 & 50.8 \\
\addlinespace
Baseline (MNv3-L) & 20.0 & 42.7 & 11.3 & 84.5 & 44.7 & 7.7 \\
RRR (MNv3-L) & 20.4 & 47.6 & 7.2 & 81.2 & 44.4 & 27.0 \\
\macam{} (MNv3-L) & 37.4 & 80.4 & 30.5 & 91.7 & 74.7 & 80.4 \\
Baseline (EffB0) & 21.0 & 45.0 & 11.2 & 85.5 & 47.7 & 10.1 \\
\macam{} (EffB0) & 39.1 & 81.8 & 30.5 & 93.5 & 76.9 & 80.5 \\
\addlinespace
Oracle: mask on $8\times8$ grid & 54.6 & 95.1 & 35.1 & 97.3 & 98.2 & 88.5 \\
Oracle: box on $8\times8$ grid & 53.9 & 93.5 & 31.3 & 95.8 & 96.4 & 87.3 \\
Oracle: mask on $16\times16$ grid & 80.6 & 100.0 & 60.0 & 100.0 & 100.0 & 100.0 \\
\bottomrule
\end{tabular}}}
\begin{tabnote}
All values in \%, over all 3,064 test slices (slice-weighted). Reference maps use no model. Class-location prior: mean tumor mask of the true class over the four training folds of each outer fold, pooled to the $8\times8$ CAM grid. Oracles: the true mask, or its bounding box, area-pooled to the grid and upsampled like a CAM; they bound what a map of that resolution can reach. Trained models: true-class CAM averaged over seeds 0--2 (RTX~4090); because slices rather than folds are weighted, overall values differ from Table~\ref{tab:main} by at most 0.4\pp{}. Post-hoc analysis.
\end{tabnote}
\end{table}

The reference maps put these numbers in context (Table~\ref{tab:references}). A random head pixel hits the tumor in 6.4\% of the slices and the class-location prior in 33.0\%. The Baseline CAM is therefore only about 10\pp{} above a map that knows nothing about the image except its label. \macam{} reached 85\% of the PG of an oracle $8\times8$ map (80.4\% vs.\ 95.1\%). Its EBPG of 30.5\% is close to the 35.1\% of the oracle, which shows that on an $8\times8$ grid even a perfect map spreads most of its energy over the tumor's neighborhood; EBPG values should be read against this ceiling, not against 100\%.

The class breakdown in Table~\ref{tab:references} shows where the gain comes from. On meningiomas, the Baseline already pointed at the tumor in 84.5\% of the slices, and \macam{} added 7.2\pp{}. On gliomas, the PG rose from 44.7\% to 74.7\%. On pituitary tumors, the Baseline map peaked on the tumor in only 7.7\% of the slices, far below the 50.8\% of the class prior, and \macam{} raised this to 80.4\%.
\begin{figure}[t]
\centering
\includegraphics[width=0.9\textwidth]{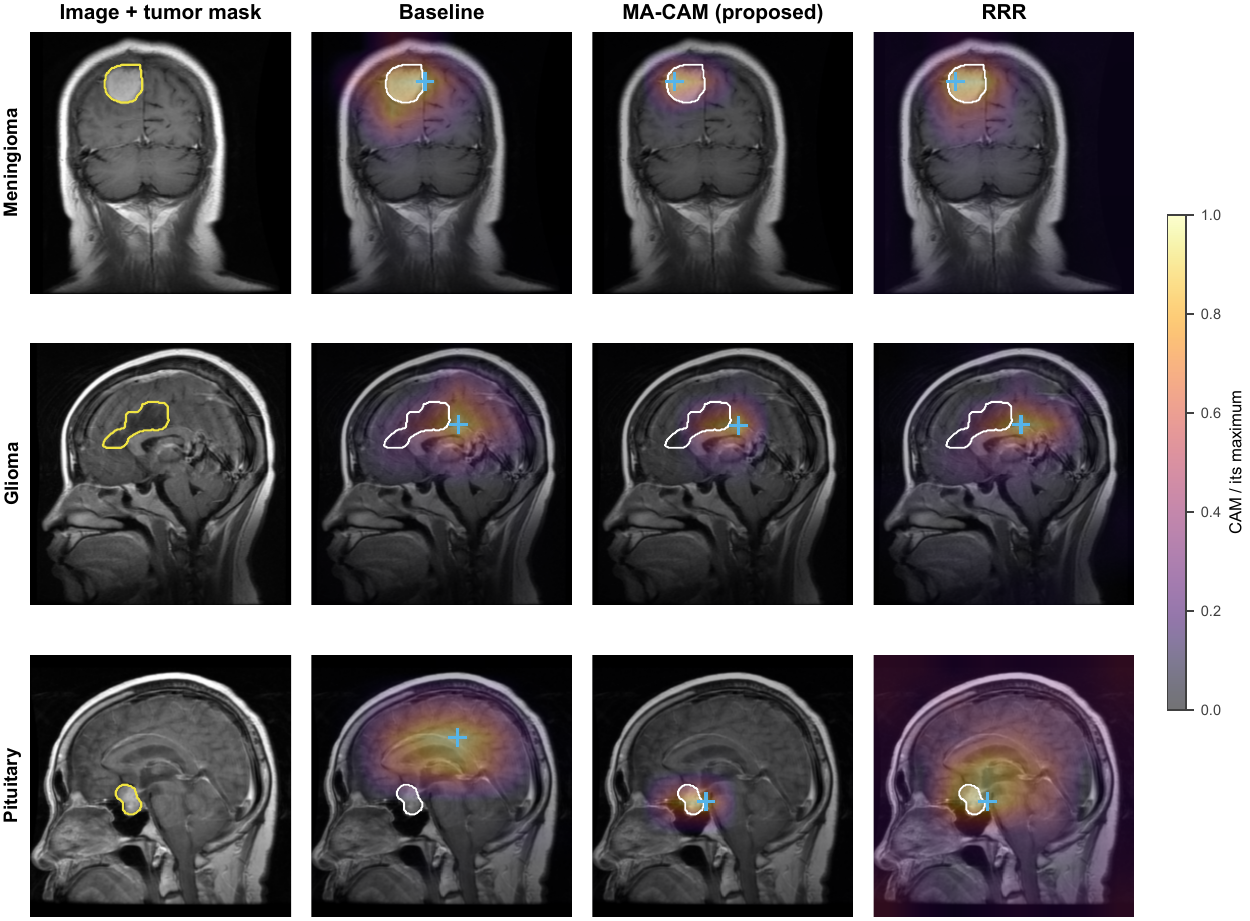}
\caption{True-class CAMs of the Baseline, \macam{} and RRR (MobileNetV3-Large, fold 1, seed 0) on the test slice with the median tumor area of each class. Contour: tumor mask; cross: highest pixel; each map is scaled to its own maximum. The pituitary example shows the typical Baseline failure: the map covers the brain above the sella.}
\label{fig:cams}
\end{figure}

\begin{figure}[t]
\centering
\includegraphics[width=0.88\textwidth]{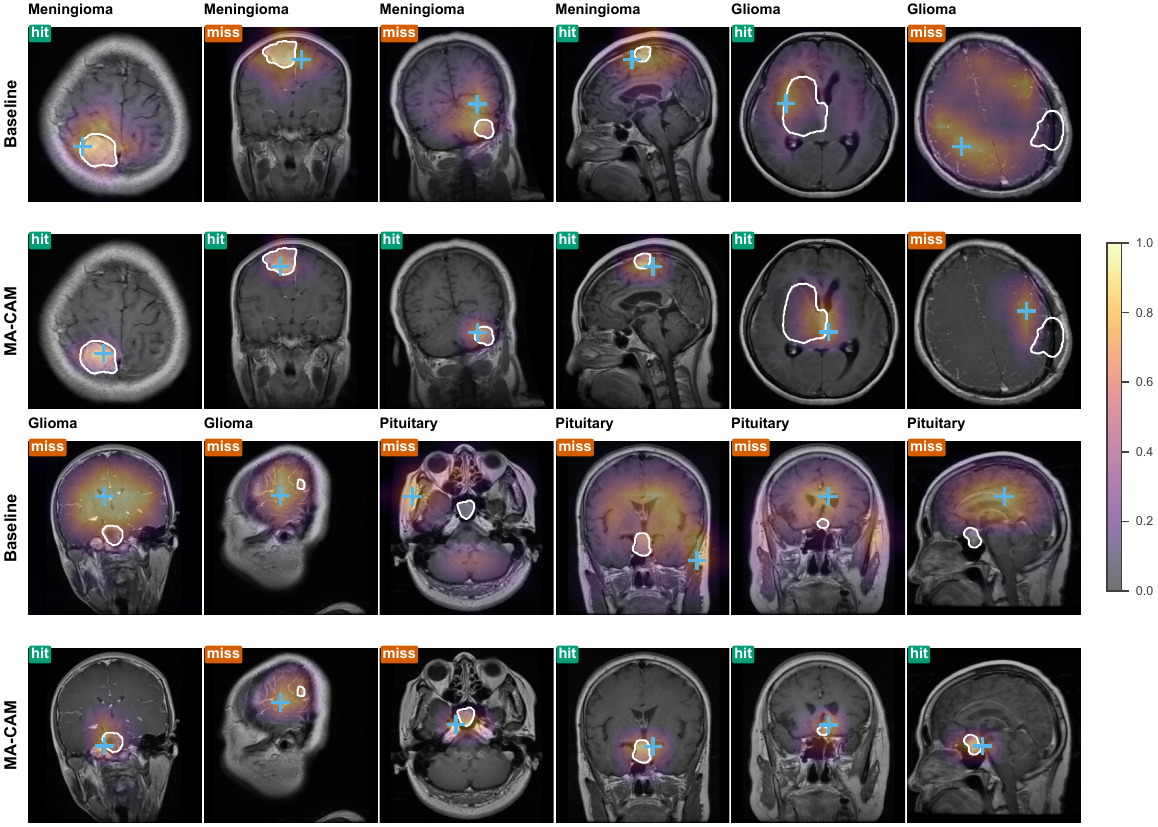}
\caption{True-class CAMs of the Baseline and \macam{} (row labels) on four randomly drawn test slices per class, six slices per block (MobileNetV3-Large, fold 1, seed 0; numpy seed 0). Contour: tumor mask; cross: highest pixel; hit or miss: Pointing Game outcome. The Baseline hits 3 of the 12 slices and \macam{} 9.}
\label{fig:random}
\end{figure}

Figures~\ref{fig:cams} and~\ref{fig:random} show selected and randomly drawn examples. The Baseline map often covers large parts of the brain or the sellar region, whereas the \macam{} map concentrates on the tumor and its surroundings. The slices in Fig.~\ref{fig:random} were drawn with a fixed seed rather than selected, so they show typical rather than favorable cases.

The gain is not limited to the true-class map that the loss constrains. The map of the predicted class, which is the map a reader would see, scored 80.9\% against 41.7\% for the Baseline. The contrastive map $\mathrm{ReLU}(\mathrm{CAM}_y-\max_{k\neq y}\mathrm{CAM}_k)$, which keeps only the evidence for the true class over its strongest competitor, scored 77.8\% against 41.4\%. The alignment of one class map therefore did not merely shift the same energy into all maps.

RRR barely moved the CAM. Its PG of 47.0\% was not significantly above that of the Baseline across runs (Holm $p=0.76$), its EBPG was lower (7.1\%), and its ECE rose to 11.15\%. \macam{} exceeded RRR by 33.6\pp{} of PG (Holm $p=0.0017$). The Deep Ensemble had the highest Macro-F1 (94.7\%) but offers no single map to explain.

\begin{table}[t]
\tbl{Localization of four explanation methods against the tumor mask (Figshare test folds, mean over 15 runs).\label{tab:xai}}
{\fittable{\begin{tabular}{@{}lcccccccc@{}}
\toprule
 & \multicolumn{4}{c}{IoU@$k$ (\%)} & \multicolumn{4}{c}{Pointing Game (\%)} \\
\cmidrule(lr){2-5}\cmidrule(l){6-9}
Model & CAM & GC & GC++ & IG & CAM & GC & GC++ & IG \\
\midrule
Baseline (MNv3-L) & 19.8 & 3.5 & 10.3 & 25.2 & 42.3 & 11.0 & 28.5 & 55.2 \\
\macam{} (MNv3-L) & 37.4$^*$ & 12.1$^*$ & 16.9$^*$ & 45.2$^*$ & 80.4$^*$ & 35.0$^*$ & 43.8$^*$ & 84.9$^*$ \\
RRR (MNv3-L)      & 20.3 & 6.8 & 15.7 & 31.9 & 47.4 & 19.0 & 38.8 & 65.1 \\
Baseline (EffB0)  & 20.8 & 2.8 & 3.2 & 28.9 & 44.8 & 9.5 & 10.3 & 61.3 \\
\macam{} (EffB0)  & 39.0$^*$ & 9.7$^*$ & 7.5$^*$ & 46.9$^*$ & 81.8$^*$ & 26.9$^*$ & 22.2$^*$ & 86.4$^*$ \\
\bottomrule
\end{tabular}}}
\begin{tabnote}
GC, GC++: Grad-CAM and Grad-CAM++ at the stride-16 stage (at the last layer they coincide with the CAM up to a constant); IG: Integrated Gradients. Holm-adjusted $p<0.05$, \macam{} vs.\ Baseline of the same backbone. CAM values differ from Table~\ref{tab:main} by at most 0.4\pp{} because the maps were recomputed with different tie handling.
\end{tabnote}
\end{table}

The gain also reached attributions that were not trained (Table~\ref{tab:xai}). On MobileNetV3-Large, the PG of Grad-CAM rose from 11.0\% to 35.0\%, that of Grad-CAM++ from 28.5\% to 43.8\%, and that of Integrated Gradients from 55.2\% to 84.9\%. Integrated Gradients never sees the CAM head, so the change reaches the sensitivity of the prediction to the input pixels. RRR improved Grad-CAM++ most among its maps (38.8\%), consistent with its gradient penalty, and reached 65.1\% on Integrated Gradients, still below \macam{}.

Accuracy did not drop, but it rarely rose. In the slice-level McNemar tests, \macam{} was significantly better in one of the three seeds on MobileNetV3-Large (Holm $p=0.029$) and never significantly worse. All nine per-seed non-inferiority tests (three seeds each for MobileNetV3-Large on the official and on the PID-root folds and for EfficientNet-B0) passed the 2\pp{} margin, with 97.5\% lower bounds between $-1.78$ and $+0.04$\pp{} (Table~\ref{tab:ni}). With a stricter margin of 1\pp{}, seven of the nine tests pass at the 95\% level and six at the 97.5\% level.

\subsection{Ablation and PID-root sensitivity}
\label{sec:res-ablation}

\begin{table}[t]
\tbl{Ablation study and PID-root sensitivity analysis (MobileNetV3-Large, RTX~4090, mean\,$\pm$\,SD over 5 folds\,$\times$\,3 seeds). Each configuration differs from its reference in one field only.\label{tab:ablation}}
{\fittable{\begin{tabular}{@{}llccc@{}}
\toprule
ID & Configuration & Slice Macro-F1 (\%) & IoU@$k$ (\%) & Pointing Game (\%) \\
\midrule
A0 & Original torchvision head, no alignment & \pmsd{93.61}{2.50} & \pmsd{18.3}{2.4} & \pmsd{38.3}{3.4} \\
A1 & Baseline (CAM head), no alignment & \pmsd{93.51}{2.93} & \pmsd{19.8}{3.3} & \pmsd{42.4}{5.5} \\
A2 & \macam{}, $r=0$\,px & \pmsd{93.61}{1.64} & \pmsd{36.1}{2.6} & \pmsd{80.5}{1.5} \\
A3 & \macam{}, full configuration & \pmsd{94.09}{1.94} & \pmsd{37.4}{2.0} & \pmsd{80.6}{1.7} \\
   & A3 without $\lambda$ warm-up & \pmsd{94.37}{1.36} & \pmsd{37.1}{2.4} & \pmsd{80.5}{2.2} \\
   & A3 with the $8\times8$ CAM only & \pmsd{94.74}{1.72} & \pmsd{35.9}{2.7} & \pmsd{80.5}{2.4} \\
A4 & RRR & \pmsd{92.76}{3.04} & \pmsd{20.2}{3.1} & \pmsd{47.0}{6.2} \\
   & A1 on PID-root folds & \pmsd{93.03}{3.61} & \pmsd{20.1}{1.7} & \pmsd{42.7}{2.0} \\
   & A3 on PID-root folds & \pmsd{93.53}{3.34} & \pmsd{36.8}{1.5} & \pmsd{79.9}{2.4} \\
\midrule
\multicolumn{2}{@{}l}{Paired effect, pp (Holm $p$)} & $\Delta$ Macro-F1 & $\Delta$ IoU@$k$ & $\Delta$ Pointing Game \\
\midrule
\multicolumn{2}{@{}l}{A0 $-$ A1} & $+0.10$ (1) & $-1.48$ (0.32) & $-4.03$ (0.057) \\
\multicolumn{2}{@{}l}{A2 $-$ A1} & $+0.11$ (1) & $+16.28$ (0.0012) & $+38.18$ (0.0012) \\
\multicolumn{2}{@{}l}{A3 $-$ A2} & $+0.47$ (1) & $+1.36$ (0.16) & $+0.08$ (1) \\
\multicolumn{2}{@{}l}{No warm-up $-$ A3} & $+0.28$ (1) & $-0.34$ (1) & $-0.09$ (1) \\
\multicolumn{2}{@{}l}{$8\times8$ CAM only $-$ A3} & $+0.66$ (1) & $-1.52$ (0.36) & $-0.13$ (1) \\
\multicolumn{2}{@{}l}{A3 $-$ A1 (PID-root folds)} & $+0.50$ (1) & $+16.77$ (0.00049) & $+37.16$ (0.00049) \\
\bottomrule
\end{tabular}}}
\begin{tabnote}
A3 is the published configuration: $\lambda=0.3$, $r=30$\,px, $\lambda$ warm-up, CAM $8\times8$ and $16\times16$. Paired effects: Wilcoxon signed-rank over 15 (fold, seed) pairs, Holm correction within the ablation family.
\end{tabnote}
\end{table}

The ablation attributes the effect to the alignment itself (Table~\ref{tab:ablation}). The loss without dilation (A2, $r=0$) already raised the PG by 38.2\pp{} over the Baseline (Holm $p=0.0012$). Dilation, warm-up and the second CAM level added nothing measurable. Because a non-significant difference does not establish equality, we tested equivalence directly (Table~\ref{tab:tost}): with a margin of $\pm2$\pp{}, A2, A3 without warm-up and A3 with the $8\times8$ CAM only are all equivalent to A3, with 90\% confidence intervals between $-1.85$ and $+1.67$\pp{}. We keep A3 as the published configuration because it was fixed before Phase~3; Sec.~\ref{sec:res-faith} shows that the dilation matters for faithfulness even though it does not matter for PG. The original torchvision head (A0) did not change accuracy.

\begin{table}[t]
\tbl{Equivalence tests for the variants that the paper describes as equivalent (post hoc).\label{tab:tost}}
{\fittable{\begin{tabular}{@{}llccc@{}}
\toprule
Comparison (CAM Pointing Game) & Unit & $\Delta$, pp & 90\% CI & Equivalent \\
\midrule
A2 ($r=0$) $-$ A3 & 15 runs & $-0.08$ & [$-1.72$, $+1.55$] & yes \\
A3 without warm-up $-$ A3 & 15 runs & $-0.09$ & [$-1.85$, $+1.67$] & yes \\
A3 with $8\times8$ CAM only $-$ A3 & 15 runs & $-0.13$ & [$-1.55$, $+1.30$] & yes \\
Masks for 10\% $-$ all masks & 233 patients & $-3.51$ & [$-4.37$, $-2.66$] & no \\
Masks for 25\% $-$ all masks & 233 patients & $-1.16$ & [$-1.92$, $-0.41$] & yes \\
Boxes $-$ masks, all patients & 233 patients & $+0.12$ & [$-0.51$, $+0.77$] & yes \\
Boxes $-$ masks, 25\% of patients & 233 patients & $+0.58$ & [$-0.27$, $+1.39$] & yes \\
\bottomrule
\end{tabular}}}
\begin{tabnote}
Two one-sided tests (TOST) with an equivalence margin of $\pm2$\pp{} of Pointing Game, declared post hoc; equivalence holds when the 90\% confidence interval lies inside the margin. Ablations: RTX~4090, paired $t$ interval over 15 (fold, seed) pairs. Annotation experiments: RTX~5090, seeds 0--4, patient-cluster bootstrap (10,000 resamples).
\end{tabnote}
\end{table}

On the PID-root folds, the effect of \macam{} was unchanged ($+37.2$\pp{} PG, Holm $p=0.00049$). Baseline Macro-F1 fell by half a point (from 93.51\% to 93.03\%), which suggests that the official folds are slightly optimistic because near-duplicate glioma slices of one root can fall into training and test.

\subsection{Faithfulness}
\label{sec:res-faith}

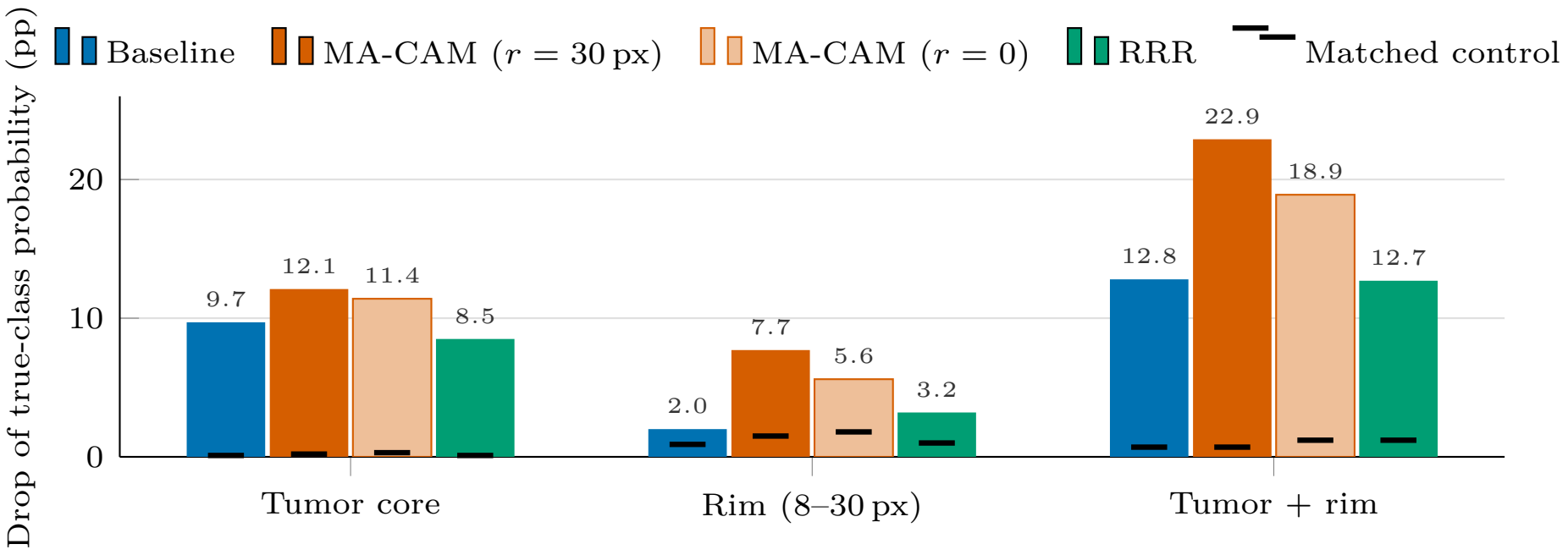
\begin{figure}[t]
\centering
\begin{tikzpicture}
\begin{axis}[
    width=12.4cm, height=4.4cm,
    ybar, bar width=0.17,
    xmin=-0.5, xmax=2.5, xtick={0,1,2},
    xticklabels={Tumor core, Rim (8--30\,px), Tumor + rim},
    ylabel={Drop of true-class probability (pp)}, ymin=0, ymax=26,
    tick label style={font=\scriptsize}, label style={font=\scriptsize},
    ymajorgrids, grid style={black!12},
    axis x line*=bottom, axis y line*=left,
    nodes near coords, every node near coord/.append style={font=\tiny, black!80},
    nodes near coords style={/pgf/number format/fixed, /pgf/number format/precision=1, /pgf/number format/fixed zerofill},
    legend style={font=\scriptsize, draw=none, fill=none, at={(0.5,1.02)}, anchor=south, legend columns=5,
      /tikz/every even column/.append style={column sep=6pt}},
    legend cell align=left]
  \addplot[fill=cbase, draw=none, bar shift=-0.27] coordinates {(0,9.7) (1,2.0) (2,12.8)};
  \addplot[fill=cmacam, draw=none, bar shift=-0.09] coordinates {(0,12.1) (1,7.7) (2,22.9)};
  \addplot[fill=cmacam!40, draw=cmacam, bar shift=0.09] coordinates {(0,11.4) (1,5.6) (2,18.9)};
  \addplot[fill=crrr, draw=none, bar shift=0.27] coordinates {(0,8.5) (1,3.2) (2,12.7)};
  \addplot[only marks, bar shift=0, mark=-, mark size=4pt, very thick, black, nodes near coords={}] coordinates {
    (-0.27,0.1) (0.73,0.9) (1.73,0.7)  (-0.09,0.2) (0.91,1.5) (1.91,0.7)
    (0.09,0.3) (1.09,1.8) (2.09,1.2)  (0.27,0.1) (1.27,1.0) (2.27,1.2)};
  \legend{Baseline, \macam{} ($r=30$\,px), \macam{} ($r=0$), RRR, Matched control}
\end{axis}
\end{tikzpicture}
\caption{Causal deletions (MobileNetV3-Large, RTX~4090, mean over 5 folds\,$\times$\,3 seeds). Bars: drop of the true-class probability after harmonic inpainting of a region; black dashes: the same for a background region of identical shape and area. Control-corrected, \macam{} relied more than the Baseline on the rim and on tumor plus rim (Holm $p\leq0.008$, also for $r=0$), and on the core by 2.4\pp{}, far below the pre-specified 10\pp{}. Without dilation ($r=0$, ablation A2), the extra reliance on the rim halved.}
\label{fig:faith}
\end{figure}

The causal deletions give a mixed answer to RQ2 (Fig.~\ref{fig:faith}). Deleting the peritumoral rim lowered the true-class probability of \macam{} by 7.7\pp{}, against 2.0\pp{} for the Baseline, whereas the matched controls cost 1.5 and 0.9\pp{}. Deleting the tumor together with the rim cost 22.9\pp{} against 12.8\pp{}. EfficientNet-B0 showed the same pattern (rim 6.8 vs.\ 3.6\pp{}). The aligned model therefore relies more on the tissue around the tumor, and this is not an artifact of the edit, because the same edit elsewhere in the head had little effect.

Part of this reliance is caused by the dilation. Trained on the undilated mask, A2 relied on the rim 2.7\pp{} more than the Baseline after control correction (Holm $p=0.008$), about half of the 5.1\pp{} of A3 (A2 vs.\ A3: $p=0.013$).

The tumor core gives a weaker result. Inpainting it cost 12.1\pp{} for \macam{} and 9.7\pp{} for the Baseline, a difference of 2.4\pp{}, far below the pre-specified criterion of 10\pp{}. Without the tumor, both models still classified 83--85\% of the slices correctly, in line with the 80--86\% reported by Akter et~al.\cite{akter2026tumour}. Deletion and insertion curves were slightly less favorable for \macam{} (deletion AUC 43.0\% vs.\ 41.3\%, where lower is better; insertion AUC 81.0\% vs.\ 83.8\%, where higher is better).

In the cascading randomization test, the Baseline map lost its structure ($\rho=-0.01$ between the original map and the map of the fully randomized network). The \macam{} map kept a correlation of 0.19 with its randomized version over all pixels but only 0.03 inside the head. The residual therefore reflects the outline of the head, which a randomized network still detects, rather than learned tumor features.

\subsection{Annotation budget, annotation quality and controls}
\label{sec:budget}

\begin{table}[t]
\tbl{Replication, annotation budget, annotation quality and controls on a second GPU (RTX~5090; 5 folds; seeds 0--4 unless stated). All rows are compared only with each other.\label{tab:x5090}}
{\fittable{\begin{tabular}{@{}lrcccccc@{}}
\toprule
 & & Macro-F1 & Patient & CAM & Gain & IG & External \\
Configuration (MobileNetV3-L unless stated) & Runs & (\%) & Acc (\%) & PG (\%) & kept (\%) & PG (\%) & Acc (\%) \\
\midrule
Baseline, seeds 0--9            & 50 & \pmsd{93.54}{2.50} & 94.8 & 43.0 & --  & 54.0 & 71.4 \\
\macam{}, seeds 0--9            & 50 & \pmsd{94.09}{2.35} & 95.9 & 79.3 & --  & 83.7 & 76.1 \\
\addlinespace
\macam{}, masks for 1\% of patients  & 25 & \pmsd{92.97}{2.41} & 94.8 & 54.2 & 31  & 62.3 & 72.2 \\
\macam{}, masks for 5\%          & 25 & \pmsd{93.38}{2.49} & 95.6 & 66.7 & 65  & 72.0 & 74.7 \\
\macam{}, masks for 10\%         & 25 & \pmsd{93.86}{2.20} & 95.5 & 75.8 & 90  & 80.2 & 76.0 \\
\macam{}, masks for 25\%         & 25 & \pmsd{93.63}{2.25} & 95.1 & 78.2 & 97  & 82.4 & 75.2 \\
\macam{}, masks for 50\%         & 25 & \pmsd{94.18}{2.03} & 95.7 & 80.4 & 103 & 85.5 & 76.5 \\
\addlinespace
\macam{}, boxes for 100\%        & 25 & \pmsd{94.25}{2.31} & 96.7 & 79.6 & 101 & 84.0 & 77.1 \\
\macam{}, boxes for 25\%         & 25 & \pmsd{94.17}{1.95} & 95.5 & 78.7 & 98  & 83.9 & 76.6 \\
\macam{}, shifted masks (control)& 25 & \pmsd{93.10}{2.56} & 94.6 & 7.5  & $-97$ & 44.0 & 72.8 \\
Multi-task segmentation          & 25 & \pmsd{93.83}{2.15} & 95.0 & 61.8 & 52  & 69.7 & 73.5 \\
\addlinespace
Baseline (ResNet-50)             & 25 & \pmsd{93.57}{2.08} & 96.1 & 32.5 & --  & 56.6 & 72.4 \\
\macam{} (ResNet-50)             & 25 & \pmsd{94.46}{1.85} & 96.7 & 71.5 & --  & 78.4 & 76.4 \\
\bottomrule
\end{tabular}}}
\begin{tabnote}
Gain kept: Pointing Game (PG) gain over the Baseline relative to the gain of \macam{} with all masks, computed on paired (fold, seed) runs (95\% bootstrap intervals in Sec.~\ref{sec:budget}). IG PG: Pointing Game of Integrated Gradients. External Acc: 373 leakage-free Nickparvar images. The first two rows use seeds 0--9; all other rows use seeds 0--4.
\end{tabnote}
\end{table}

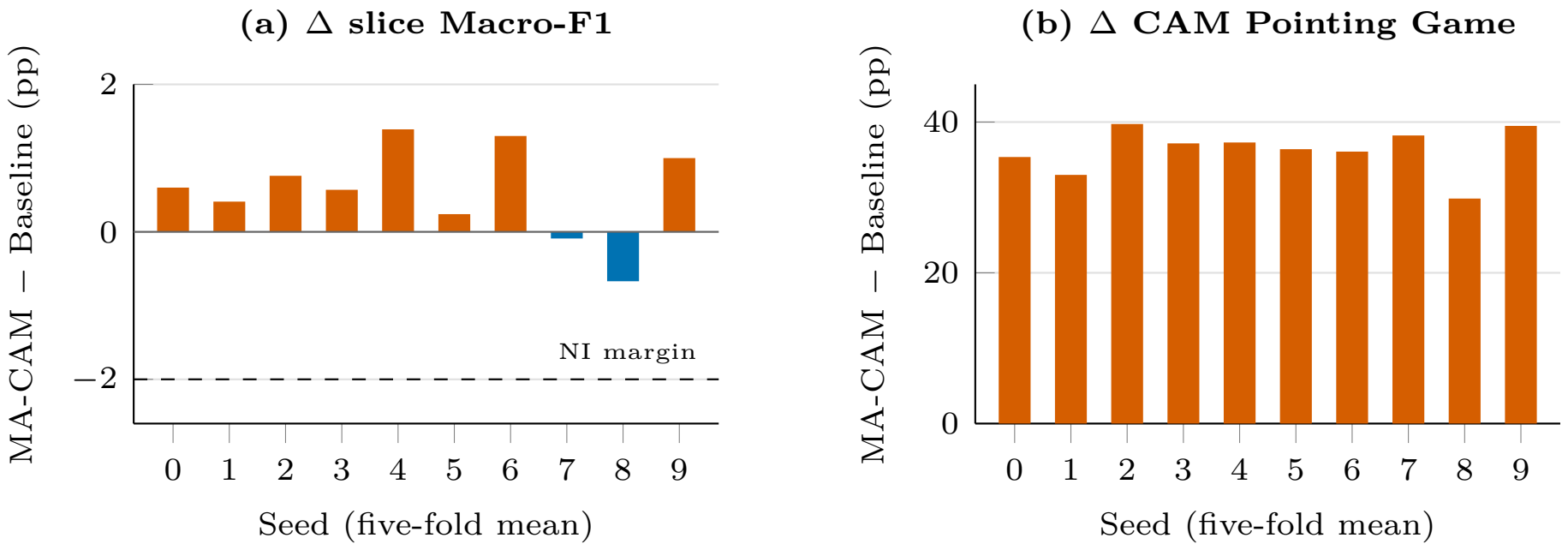
\begin{figure}[t]
\centering
\begin{tikzpicture}
\pgfplotsset{
  seeds/.style={
    width=6.1cm, height=4.2cm,
    ybar, bar width=7pt, bar shift=0pt,
    xmin=-0.7, xmax=9.7, xtick={0,...,9},
    xlabel={Seed (five-fold mean)},
    tick label style={font=\scriptsize}, label style={font=\scriptsize}, title style={font=\scriptsize\bfseries},
    ymajorgrids, grid style={black!12},
    axis x line*=bottom, axis y line*=left}}
\begin{axis}[seeds, title={(a) $\Delta$ slice Macro-F1}, ylabel={\macam{} $-$ Baseline (pp)}, ymin=-2.6, ymax=2]
  \addplot[fill=cmacam, draw=none] coordinates {(0,0.60) (1,0.41) (2,0.76) (3,0.57) (4,1.39) (5,0.24) (6,1.30) (9,1.00)};
  \addplot[fill=cbase, draw=none] coordinates {(7,-0.09) (8,-0.67)};
  \draw[black!60] (axis cs:-0.7,0) -- (axis cs:9.7,0);
  \draw[black, dashed] (axis cs:-0.7,-2) -- (axis cs:9.7,-2);
  \node[font=\tiny, anchor=south east] at (axis cs:9.6,-2) {NI margin};
\end{axis}
\begin{axis}[seeds, xshift=6.5cm, title={(b) $\Delta$ CAM Pointing Game}, ylabel={\macam{} $-$ Baseline (pp)}, ymin=0, ymax=45]
  \addplot[fill=cmacam, draw=none] coordinates {(0,35.36) (1,32.99) (2,39.74) (3,37.17) (4,37.29) (5,36.40) (6,36.08) (7,38.22) (8,29.85) (9,39.49)};
\end{axis}
\end{tikzpicture}
\caption{Ten-seed replication on the RTX~5090 (MobileNetV3-Large). Each bar is the five-fold mean difference \macam{} $-$ Baseline for one seed; in (a), blue bars mark the two seeds in which the Baseline was better. Dashed line: non-inferiority margin of $-2$\pp.}
\label{fig:seeds}
\end{figure}

The second GPU reproduced the main result with ten seeds (Table~\ref{tab:x5090}). The PG rose from 43.0\% to 79.3\%, a paired gain of 36.3\pp{} (95\% CI 34.3--38.2, Holm $p<10^{-8}$) that was positive in every seed (Fig.~\ref{fig:seeds}). Macro-F1 rose by 0.55\pp{} (NI bound $+0.19$\pp{}) and patient accuracy by 1.16\pp{}. Two of the ten seeds favored the Baseline in Macro-F1, neither beyond the margin.

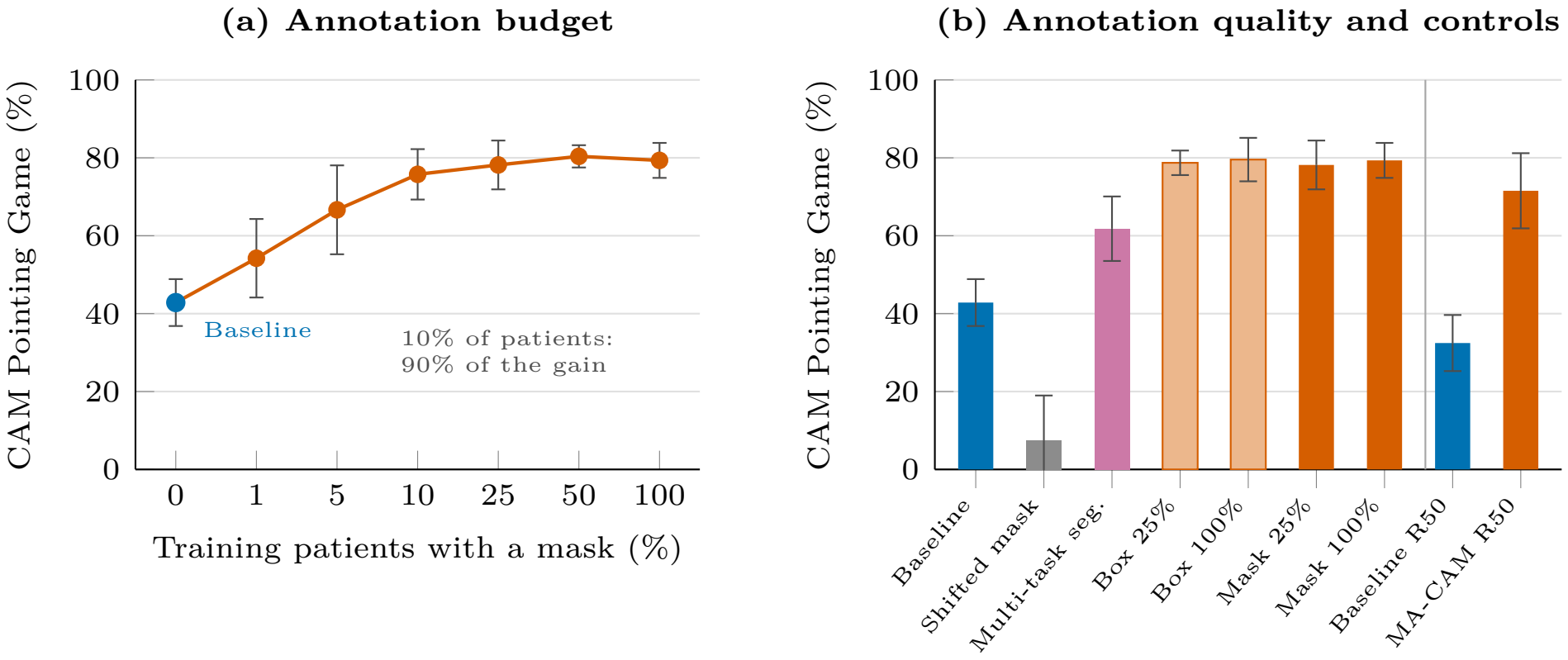
\begin{figure}[t]
\centering
\begin{tikzpicture}
\pgfplotsset{
  common/.style={
    height=4.7cm,
    tick label style={font=\scriptsize}, label style={font=\scriptsize}, title style={font=\scriptsize\bfseries},
    ymajorgrids, grid style={black!12},
    axis x line*=bottom, axis y line*=left,
    error bars/y dir=both, error bars/y explicit,
    error bars/error bar style={black!70},
    ylabel={CAM Pointing Game (\%)}, ymin=0, ymax=100}}
\begin{axis}[common, width=6.1cm, title={(a) Annotation budget}, xmin=-0.5, xmax=6.5,
    xtick={0,...,6}, xticklabels={0,1,5,10,25,50,100},
    xlabel={Training patients with a mask (\%)}]
  \addplot[cmacam, thick, mark=*, mark size=1.6pt] coordinates {
    (0,42.84) +- (0,6.02) (1,54.22) +- (0,10.08) (2,66.65) +- (0,11.41) (3,75.76) +- (0,6.47)
    (4,78.17) +- (0,6.27) (5,80.38) +- (0,2.86) (6,79.34) +- (0,4.49)};
  \addplot[only marks, mark=*, mark size=2pt, cbase] coordinates {(0,42.84)};
  \node[font=\tiny, anchor=west, text=cbase] at (axis cs:0.15,36) {Baseline};
  \node[font=\tiny, anchor=north west, text=black!70, align=left] at (axis cs:2.6,40) {10\% of patients:\\90\% of the gain};
\end{axis}
\begin{axis}[common, width=6.6cm, xshift=6.4cm, title={(b) Annotation quality and controls},
    ybar, bar width=8pt, bar shift=0pt, xmin=-0.6, xmax=8.6, xtick={0,...,8},
    xticklabels={Baseline, Shifted mask, Multi-task seg., Box 25\%, Box 100\%, Mask 25\%, Mask 100\%, Baseline R50, \macam{} R50},
    x tick label style={rotate=50, anchor=east, font=\tiny}]
  \addplot[fill=cbase, draw=none] coordinates {(0,42.84) +- (0,6.02) (7,32.45) +- (0,7.20)};
  \addplot[fill=cgray, draw=none] coordinates {(1,7.46) +- (0,11.52)};
  \addplot[fill=cseg, draw=none] coordinates {(2,61.80) +- (0,8.28)};
  \addplot[fill=cmacam!45, draw=cmacam] coordinates {(3,78.72) +- (0,3.15) (4,79.55) +- (0,5.58)};
  \addplot[fill=cmacam, draw=none] coordinates {(5,78.17) +- (0,6.27) (6,79.34) +- (0,4.49) (8,71.54) +- (0,9.65)};
  \draw[black!35] (axis cs:6.6,0) -- (axis cs:6.6,100);
\end{axis}
\end{tikzpicture}
\caption{Annotation cost (RTX~5090; MobileNetV3-Large unless marked R50 for ResNet-50; mean\,$\pm$\,SD over 25 runs, 5 folds\,$\times$\,seeds 0--4). (a) Masks enter the loss only for a nested random subset of training patients; 0\% is the Baseline. (b) \macam{} aligned on masks, on bounding boxes (light bars) or on masks moved off the tumor (shifted mask, negative control), and a multi-task segmentation model trained on the same masks. Every model is scored against the true mask. Macro-F1 is in Table~\ref{tab:x5090}.}
\label{fig:budget}
\end{figure}

A small share of masks recovers most of the gain (Fig.~\ref{fig:budget}a). Masks for 1\%, 5\%, 10\%, 25\% and 50\% of the patients retained 31\%, 65\%, 90\%, 97\% and 103\% of it. Even 1\% of the patients, about two patients per training set, raised the PG by 11\pp{}. Every budget stayed significantly above the Baseline (Holm $p\leq0.0001$). By TOST, 25\% of the masks is equivalent to full annotation within $\pm2$\pp{}, whereas 10\% is not (Table~\ref{tab:tost}).

Bounding boxes worked as well as masks (Fig.~\ref{fig:budget}b). Boxes for all patients retained 101\% of the gain (95\% CI 92--109\%), and boxes for 25\% of the patients 98\%; both are equivalent to masks within $\pm2$\pp{}. Part of this result follows from the coarse map. An $8\times8$ oracle built from the box scores 93.5\% PG against the true mask, close to the 95.1\% of the mask oracle, and after dilation by 30 pixels the box and mask targets overlap with an IoU of 0.86.

The shifted-mask control separates the effect of the annotation from that of the loss. The same objective trained on masks at the wrong place drove the PG down to 7.5\%, 35.4\pp{} below the Baseline, with unchanged Macro-F1 (Table~\ref{tab:x5090}). The network classifies equally well while looking elsewhere, so the classification task alone does not determine where the CAM points; the alignment target does.

The multi-task segmentation model reached 61.8\% PG, 17.5\pp{} below \macam{} (95\% CI 14.2--21.1, Holm $p<10^{-4}$). This comparison favors \macam{}, which optimizes that CAM directly. On Grad-CAM++ the two models did not differ ($p=0.58$), but Integrated Gradients favored \macam{} by 13.9\pp{}.

\subsection{Other backbones and a stronger recipe}
\label{sec:res-robust}

On ResNet-50, \macam{} raised the PG from 32.5\% to 71.5\% ($+39.1$\pp{}, Holm $p<10^{-4}$) and Macro-F1 by 0.90\pp{}. The PG of Integrated Gradients rose by 21.8\pp{}, whereas the change on Grad-CAM++ was not significant ($p=0.23$).

\begin{table}[t]
\tbl{Stronger training recipe (E9, RTX~5090): $512\times512$ input, up to 100 epochs, patience 20, $r=60$\,px, Pointing Game tolerance 16\,px; 5 folds\,$\times$\,seeds 0--2.\label{tab:e9}}
{\fittable{\begin{tabular}{@{}llccccc@{}}
\toprule
Backbone & Model & Macro-F1 (\%) & Patient Acc (\%) & IoU@$k$ (\%) & PG (\%) & NI bound (pp) \\
\midrule
MobileNetV3-L & Baseline & \pmsd{94.55}{1.53} & 94.6 & 24.1 & 47.1 & \\
              & \macam{} & \pmsd{94.54}{1.37} & 96.2 & 46.9 & 87.6 & $-1.16$ \\
ResNet-50     & Baseline & \pmsd{94.66}{1.66} & 96.1 & 16.9 & 42.4 & \\
              & \macam{} & \pmsd{94.53}{1.65} & 97.0 & 39.4 & 83.1 & $-1.92$ \\
\bottomrule
\end{tabular}}}
\begin{tabnote}
NI bound: one-sided 95\% $t$ lower bound of the \macam{} $-$ Baseline difference in slice Macro-F1 over the three seed means (margin $-2$\pp). PG gain: $+40.5$\pp{} (MobileNetV3-L) and $+40.6$\pp{} (ResNet-50); Wilcoxon signed-rank over 15 (fold, seed) pairs, Holm-adjusted $p=1.2\times10^{-4}$ for both.
\end{tabnote}
\end{table}

The stronger E9 recipe addresses the concern that our Baselines were undertrained (Table~\ref{tab:e9}). At 512 pixels and with up to 100 epochs, Baseline Macro-F1 rose by about 1\pp{} to 94.55\% (MobileNetV3-Large) and 94.66\% (ResNet-50). The localization gain did not shrink: it was $+40.5$\pp{} on MobileNetV3-Large (from 47.1\% to 87.6\%) and $+40.6$\pp{} on ResNet-50 (Holm $p=1.2\times10^{-4}$ for both). Macro-F1 was non-inferior on both backbones at the pre-declared 95\% level (bounds $-1.16$ and $-1.92$\pp{}). The ResNet-50 comparison rests on three seeds and would fail at the 97.5\% level ($-2.77$\pp{}), but it passes the patient-level re-analysis even at that level ($-1.17$\pp{}; Table~\ref{tab:ni}). \macam{} reached 96.2\% and 97.0\% patient accuracy.

\subsection{Patient-level re-analysis}
\label{sec:res-cluster}

\begin{table}[t]
\tbl{Patient-cluster re-analysis of the main paired comparisons. Unit of resampling: the 233 test patients (all five outer folds pooled); per-slice differences averaged over seeds.\label{tab:cluster}}
{\fittable{\begin{tabular}{@{}llccc@{}}
\toprule
 & & \multicolumn{2}{c}{CAM Pointing Game} & Slice Macro-F1 \\
\cmidrule(lr){3-4}\cmidrule(l){5-5}
GPU & Comparison (seeds) & $\Delta$, pp [95\% CI] & Holm $p$ & $\Delta$, pp (NI bound) \\
\midrule
RTX 4090 & \macam{} vs.\ Baseline, MNv3-L (0--2) & $+37.7$ [33.4, 42.1] & 0.0007 & $+0.68$ ($-0.07$) \\
         & \macam{} vs.\ Baseline, EffB0 (0--2) & $+36.8$ [32.7, 41.0] & 0.0007 & $+0.50$ ($-0.22$) \\
         & RRR vs.\ Baseline, MNv3-L (0--2) & $+5.0$ [2.5, 7.5] & 0.0007 & $-0.76$ ($-1.44$) \\
         & \macam{} vs.\ RRR, MNv3-L (0--2) & $+32.8$ [29.4, 36.2] & 0.0007 & -- \\
\addlinespace
RTX 5090 & E1: \macam{} vs.\ Baseline (0--9) & $+36.0$ [31.9, 40.2] & 0.0022 & $+0.57$ ($+0.08$) \\
         & E2: masks for 10\% vs.\ all masks (0--4) & $-3.5$ [$-4.5$, $-2.5$] & 0.0022 & -- \\
         & E2: masks for 25\% vs.\ all masks (0--4) & $-1.2$ [$-2.1$, $-0.3$] & 0.041 & -- \\
         & E6: boxes vs.\ masks, all patients (0--4) & $+0.1$ [$-0.6$, 0.9] & 0.74 & -- \\
         & E6: boxes vs.\ masks, 25\% of patients (0--4) & $+0.6$ [$-0.5$, 1.5] & 0.54 & -- \\
         & E7: shifted masks vs.\ Baseline (0--4) & $-35.3$ [$-39.2$, $-31.3$] & 0.0022 & $-0.07$ ($-0.46$) \\
         & E3: \macam{} vs.\ multi-task seg.\ (0--4) & $+17.2$ [13.3, 21.3] & 0.0022 & $+0.01$ ($-0.63$) \\
         & E4: \macam{} vs.\ Baseline, ResNet-50 (0--4) & $+39.0$ [35.8, 42.2] & 0.0022 & $+0.94$ ($+0.38$) \\
         & E9: \macam{} vs.\ Baseline, MNv3-L, 512\,px (0--2) & $+40.3$ [36.2, 44.4] & 0.0022 & $-0.02$ ($-0.60$) \\
         & E9: \macam{} vs.\ Baseline, ResNet-50, 512\,px (0--2) & $+40.2$ [36.1, 44.3] & 0.0022 & $-0.18$ ($-0.98$) \\
\bottomrule
\end{tabular}}}
\begin{tabnote}
$\Delta$: slice-weighted difference over all 3,064 test slices. CI: patient-cluster bootstrap (10,000 resamples). $p$: patient-level sign-flip permutation test (10,000 flips), Holm-corrected within each GPU family (7 and 22 tests); 0.0007 and 0.0022 are the smallest values attainable with 10,000 flips. NI bound: one-sided 95\% bootstrap lower bound of the Macro-F1 difference, computed per seed and averaged; every comparison clears the $-2$\pp{} margin. This analysis was added after the original run-level tests (post hoc).
\end{tabnote}
\end{table}

Resampling patients instead of runs left every main conclusion in place (Table~\ref{tab:cluster}). The PG gain of \macam{} over the Baseline ranged from 36.0 to 40.3\pp{}, with every 95\% interval above 31\pp{}, and all Macro-F1 comparisons cleared the 2\pp{} margin. Table~\ref{tab:ni} shows how the run-level NI conclusions depend on the confidence level and the margin. Only two conclusions change: the E9 ResNet-50 comparison at the 97.5\% level, discussed above, and several comparisons at a margin of 1\pp{}.

\begin{table}[t]
\tbl{Sensitivity of the run-level non-inferiority conclusions to the confidence level and to the margin (post hoc).\label{tab:ni}}
{\fittable{\begin{tabular}{@{}lccccc@{}}
\toprule
 & $\Delta$ & \multicolumn{2}{c}{Lower bound} & \multicolumn{2}{c}{Non-inferior at} \\
\cmidrule(lr){3-4}\cmidrule(l){5-6}
Comparison & Macro-F1 & 95\% & 97.5\% & $\delta=2$ & $\delta=1$ \\
\midrule
\multicolumn{6}{@{}l}{\emph{RTX 4090, per seed, patient bootstrap}} \\
MNv3-L, cvind folds, seed 0 & $+1.45$ & $+0.14$ & $-0.11$ & \checkmark\,/\,\checkmark & \checkmark\,/\,\checkmark \\
MNv3-L, cvind folds, seed 1 & $+0.16$ & $-0.95$ & $-1.18$ & \checkmark\,/\,\checkmark & \checkmark\,/\,$\times$ \\
MNv3-L, cvind folds, seed 2 & $+0.42$ & $-0.56$ & $-0.77$ & \checkmark\,/\,\checkmark & \checkmark\,/\,\checkmark \\
MNv3-L, PID-root folds, seed 0 & $-0.05$ & $-1.32$ & $-1.58$ & \checkmark\,/\,\checkmark & $\times$\,/\,$\times$ \\
MNv3-L, PID-root folds, seed 1 & $+0.72$ & $-0.59$ & $-0.84$ & \checkmark\,/\,\checkmark & \checkmark\,/\,\checkmark \\
MNv3-L, PID-root folds, seed 2 & $+0.79$ & $-0.22$ & $-0.43$ & \checkmark\,/\,\checkmark & \checkmark\,/\,\checkmark \\
EffB0, cvind folds, seed 0 & $+0.82$ & $-0.05$ & $-0.20$ & \checkmark\,/\,\checkmark & \checkmark\,/\,\checkmark \\
EffB0, cvind folds, seed 1 & $+1.23$ & $+0.24$ & $+0.04$ & \checkmark\,/\,\checkmark & \checkmark\,/\,\checkmark \\
EffB0, cvind folds, seed 2 & $-0.56$ & $-1.58$ & $-1.78$ & \checkmark\,/\,\checkmark & $\times$\,/\,$\times$ \\
\addlinespace
\multicolumn{6}{@{}l}{\emph{RTX 5090, $t$ bound over seed means}} \\
E1: \macam{} vs Baseline (MNv3-L) & $+0.55$ & $+0.19$ & $+0.10$ & \checkmark\,/\,\checkmark & \checkmark\,/\,\checkmark \\
E4: \macam{} vs Baseline (ResNet-50) & $+0.90$ & $+0.40$ & $+0.26$ & \checkmark\,/\,\checkmark & \checkmark\,/\,\checkmark \\
E9: \macam{} vs Baseline (MNv3-L, 512 px) & $-0.01$ & $-1.16$ & $-1.70$ & \checkmark\,/\,\checkmark & $\times$\,/\,$\times$ \\
E9: \macam{} vs Baseline (ResNet-50, 512 px) & $-0.14$ & $-1.92$ & $-2.77$ & \checkmark\,/\,$\times$ & $\times$\,/\,$\times$ \\
E6: boxes 100\% vs Baseline (MNv3-L) & $+1.11$ & $+0.78$ & $+0.68$ & \checkmark\,/\,\checkmark & \checkmark\,/\,\checkmark \\
\bottomrule
\end{tabular}}}
\begin{tabnote}
Slice Macro-F1 differences and one-sided lower confidence bounds in pp. Check marks: non-inferior at the one-sided 95\,/\,97.5\% level. Declared levels: 97.5\% for the per-seed RTX~4090 tests (margin set after Phase~2) and 95\% for the RTX~5090 $t$ bounds (pre-declared). The per-seed RTX~4090 bounds use 10,000 patient resamples. In the patient-cluster re-analysis (post hoc; 95\% bounds in Table~\ref{tab:cluster}), all 10 comparisons are non-inferior at $\delta=2$ at both levels; at $\delta=1$, RRR fails at both levels and E9 ResNet-50 at 97.5\% (bound $-1.17$\pp{}).
\end{tabnote}
\end{table}

Two statements change at the patient level. The PG gain of RRR, 5.0\pp{} (95\% CI 2.5--7.5), becomes significant, so RRR does move the CAM slightly. The shortfall of partial annotation is also significant: masks for 10\% and 25\% of the patients gave 3.5 and 1.2\pp{} less PG than full annotation (Holm $p=0.0022$ and $0.041$). For 25\%, this shortfall is significant and at the same time inside the equivalence margin, that is, real but small.

\subsection{External test and data leakage}
\label{sec:external}

\begin{table}[t]
\tbl{Copies of Figshare slices in the Kaggle tumor images that passed a perceptual-hash (pHash) audit.\label{tab:leakage}}
{\fittable{\begin{tabular}{@{}lcccccc@{}}
\toprule
 & Pass pHash & Figshare & Horizontally & Augmented & Label & Leakage- \\
Set & (Hamming $>6$) & copies & flipped & files & agreement & free \\
\midrule
Nickparvar & 3,355 & 2,982 (88.9\%) & 2,825 & 156 & 100\% & 373 \\
Bounding-box set & 1,079 & 920 (85.3\%) & 920 & 0 & 100\% & 159 \\
\bottomrule
\end{tabular}}}
\begin{tabnote}
A copy is an image whose maximum normalized cross-correlation (NCC, $64\times64$, original or flipped Figshare slice) exceeds 0.884, the 99th percentile of the no-tumor images, which cannot be Figshare slices. At stricter thresholds 2,859 / 2,792 (Nickparvar) and 916 / 903 (bounding-box set) copies remain at NCC $>0.90$ / $>0.95$. The flipped and augmented columns overlap and do not add up to the copies: of the 2,982 Nickparvar copies, 2,874 exceed the NCC threshold (2,825 matched in flipped and 49 in original orientation) and 108 are augmented files that the NCC check missed; 48 further augmented files are also NCC matches. Label agreement: share of copies whose Kaggle label equals the label of the matched slice.
\end{tabnote}
\end{table}

\begin{figure}[t]
\centering
\includegraphics[width=0.9\textwidth]{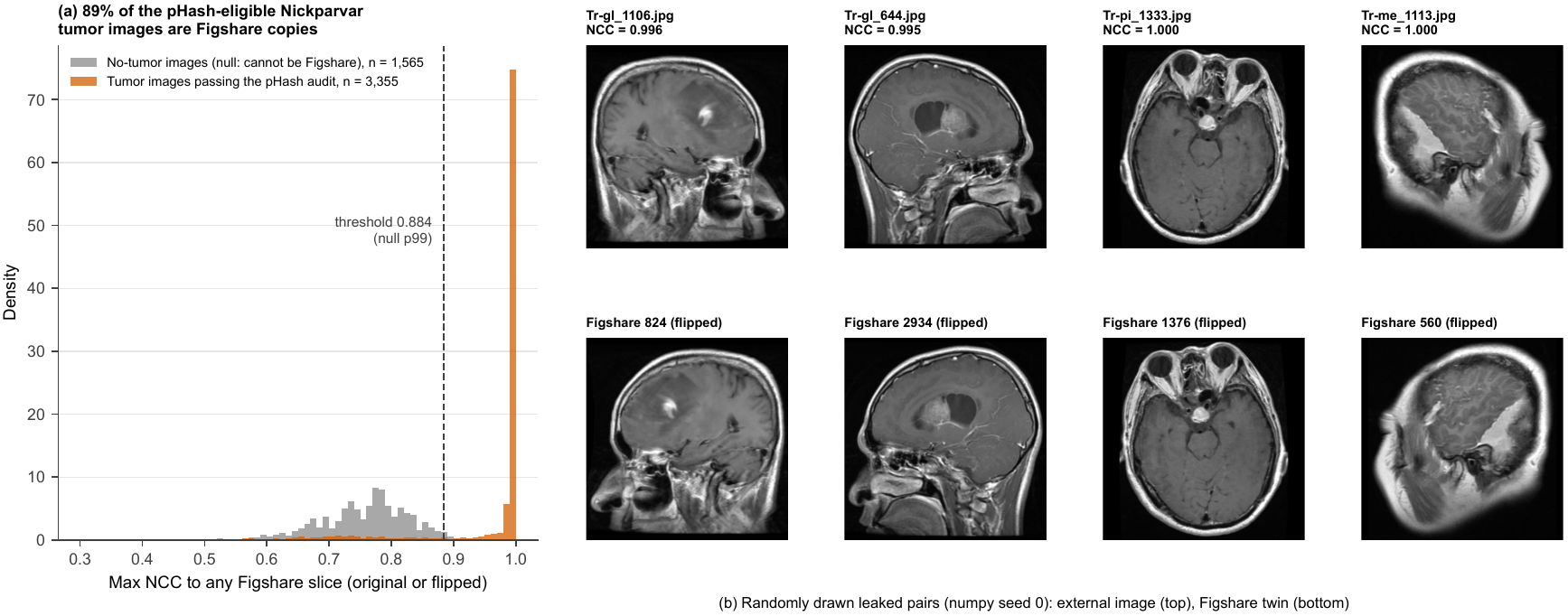}
\caption{Overlap audit of the Kaggle sets against Figshare. (a) Maximum normalized cross-correlation (NCC) of each image with any Figshare slice, original or horizontally flipped. Gray: no-tumor images, which define the threshold (dashed, 99th percentile); orange: tumor images that passed a perceptual-hash audit. (b) Randomly drawn leaked pairs: the external image (top) is a flipped copy of a Figshare slice (bottom).}
\label{fig:leakage}
\end{figure}

Most external tumor images were copies of Figshare slices (Table~\ref{tab:leakage}, Fig.~\ref{fig:leakage}). Of the 3,355 hash-filtered Nickparvar tumor images, 2,982 (88.9\%) were copies: 2,825 flipped, 49 unflipped and 108 files marked as augmented. In the box set, 920 of 1,079 images (85.3\%) were flipped copies, all with the same label as their Figshare counterpart. Most hash-filtered tumor images lie far above the threshold set by the no-tumor images (Fig.~\ref{fig:leakage}a), and the counts change little at stricter thresholds. On the hash-filtered pool, our models reached 92.4--95.5\% Macro-F1, which mostly measures memorization.

\begin{table}[t]
\tbl{External test on leakage-free images (inference only, RTX~4090 models, Figshare-fitted temperature; mean\,$\pm$\,SD over 5 folds).\label{tab:external}}
{\fittable{\begin{tabular}{@{}lcccccc@{}}
\toprule
 & \multicolumn{3}{c}{373 Nickparvar tumor images} & \multicolumn{2}{c}{159 box images: PG} & No-tumor \\
\cmidrule(lr){2-4}\cmidrule(lr){5-6}
Model & Acc & Macro-F1 & ECE & CAM & GC++ & AUROC \\
\midrule
Baseline (MNv3-L) & \pmsd{70.3}{4.2} & \pmsd{65.7}{3.8} & \pmsd{17.7}{3.6} & \pmsd{74.0}{2.2} & \pmsd{38.4}{4.2} & 0.586 \\
\macam{} (MNv3-L) & \pmsd{77.2}{2.1}$^*$ & \pmsd{73.7}{2.5}$^*$ & \pmsd{14.5}{4.0}$^*$ & \pmsd{85.7}{1.1}$^*$ & \pmsd{45.3}{6.1} & 0.677$^*$ \\
RRR (MNv3-L)      & \pmsd{74.4}{6.5} & \pmsd{70.0}{6.0} & \pmsd{14.1}{4.0} & \pmsd{77.1}{6.8} & \pmsd{60.1}{4.7} & 0.602 \\
Baseline (EffB0)  & \pmsd{72.8}{3.7} & \pmsd{68.3}{3.3} & \pmsd{16.9}{3.3} & \pmsd{79.1}{1.7} & \pmsd{10.7}{2.0} & 0.612 \\
\macam{} (EffB0)  & \pmsd{79.4}{2.0}$^*$ & \pmsd{75.7}{1.8}$^*$ & \pmsd{12.8}{1.7}$^*$ & \pmsd{89.7}{1.3}$^*$ & \pmsd{21.5}{3.0}$^*$ & 0.689$^*$ \\
Deep Ensemble ($5\times$MNv3-L) & 72.0 & 67.6 & 14.3 & -- & -- & 0.589 \\
\bottomrule
\end{tabular}}}
\begin{tabnote}
Values in \% except AUROC. PG: box Pointing Game; GC++: Grad-CAM++ at stride 16. No-tumor AUROC: MSP separating 1,565 no-tumor images from the tumor images. $^*$Holm-adjusted Wilcoxon $p<0.05$, \macam{} vs.\ Baseline of the same backbone; this external analysis was defined after the leakage was found and is a post-hoc sensitivity family. On Grad-CAM++, RRR exceeds \macam{} (Holm $p<0.05$).
\end{tabnote}
\end{table}

The leakage-free remainder is small and skewed: 373 Nickparvar images (250 meningioma, 80 glioma and 43 pituitary, of mixed sequences) and 159 box images, 138 of them meningiomas. Every model lost 15--25\pp{} of accuracy on these images (Table~\ref{tab:external}), consistent with a shift in acquisition and sequence. \macam{} lost less. Accuracy rose from 70.3\% to 77.2\% on MobileNetV3-Large and from 72.8\% to 79.4\% on EfficientNet-B0, with a lower ECE, a higher no-tumor AUROC and a higher box PG (85.7\% vs.\ 74.0\%).

\begin{figure}[t]
\centering
\begin{tikzpicture}
\pgfplotsset{
  ext/.style={
    height=4.6cm,
    tick label style={font=\scriptsize}, label style={font=\scriptsize}, title style={font=\scriptsize\bfseries},
    ymajorgrids, grid style={black!12},
    axis x line*=bottom, axis y line*=left}}
\begin{axis}[ext, width=6.3cm, title={(a) Recall by true class (MobileNetV3-L)},
    ybar, bar width=0.22, ymin=50, ylabel={Recall (\%)},
    xmin=-0.6, xmax=2.6, xtick={0,1,2},
    ymax=108, ytick={50,60,...,100},
    xticklabels={Meningioma\\(250), Glioma\\(80), Pituitary\\(43)}, x tick label style={font=\tiny, align=center},
    legend style={font=\tiny, draw=none, fill=none, at={(0.5,0.99)}, anchor=north, legend columns=3},
    legend cell align=left]
  \addplot[fill=cbase, draw=none, bar shift=-0.24] coordinates {(0,69.1) (1,66.5) (2,84.5)};
  \addplot[fill=crrr, draw=none, bar shift=0] coordinates {(0,75.4) (1,62.9) (2,89.5)};
  \addplot[fill=cmacam, draw=none, bar shift=0.24] coordinates {(0,77.8) (1,73.0) (2,81.7)};
  \legend{Baseline, RRR, \macam{}}
\end{axis}
\begin{axis}[ext, width=6.6cm, xshift=6.5cm, title={(b) Paired difference vs.\ Baseline},
    ybar, bar width=0.28, bar shift=0pt, ymin=0, ymax=17, ylabel={Difference per image (pp)},
    xmin=-0.6, xmax=5.6, xtick={0,...,5},
    xticklabels={\macam{}, \macam{} EB0, RRR, \macam{}, \macam{} EB0, RRR},
    x tick label style={rotate=35, anchor=east, font=\tiny},
    error bars/y dir=both, error bars/y explicit, error bars/error bar style={black!75}]
  \addplot[fill=cmacam, draw=none] coordinates {(0,6.92) += (0,1.72) -= (0,1.66) (1,6.60) += (0,1.70) -= (0,1.72)
    (3,11.74) += (0,3.56) -= (0,3.23) (4,10.65) += (0,3.69) -= (0,3.40)};
  \addplot[fill=crrr, draw=none] coordinates {(2,4.06) += (0,1.72) -= (0,1.70) (5,3.10) += (0,2.43) -= (0,2.31)};
  \draw[black!35] (axis cs:2.5,0) -- (axis cs:2.5,17);
  \node[font=\tiny, anchor=north] at (axis cs:1,16.5) {Accuracy (373)};
  \node[font=\tiny, anchor=north] at (axis cs:4,16.5) {Box PG (159)};
\end{axis}
\end{tikzpicture}
\caption{Leakage-free external test (RTX~4090 models, 5 folds\,$\times$\,3 seeds; post hoc). (a) Recall on the 373 Nickparvar images, pooled over runs: \macam{} raised the recall of meningioma and glioma, so its accuracy gain is not a shift toward the majority class. (b) Per image, correctness (or the box Pointing Game hit) averaged over the 15 runs of each arm, minus the Baseline of the same backbone (EB0: EfficientNet-B0; others MobileNetV3-Large); bars: 95\% image-bootstrap intervals, all Holm $p\leq0.01$.}
\label{fig:external}
\end{figure}
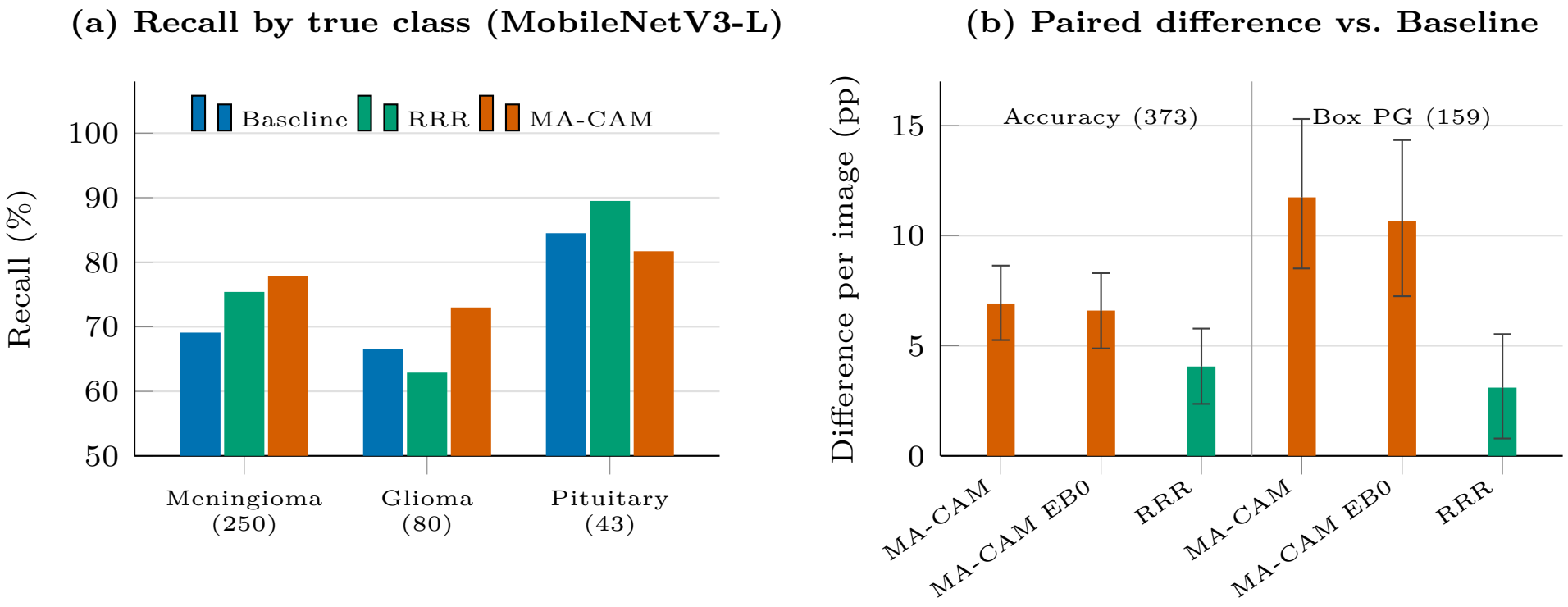

The gain was not a shift toward the majority class (Fig.~\ref{fig:external}a). Recall rose for meningioma (from 69.1\% to 77.8\%) and glioma (from 66.5\% to 73.0\%) and fell slightly for pituitary tumors (from 84.5\% to 81.7\%). Per image (Fig.~\ref{fig:external}b), \macam{} was 6.9\pp{} more accurate than the Baseline (95\% image-bootstrap CI 5.3--8.6) and hit 11.7\pp{} more boxes; RRR gained 4.1\pp{} of accuracy. The RTX~5090 models repeated the accuracy gain (from 71.4\% to 76.1\%; Table~\ref{tab:x5090}). Caveats: the analysis is post hoc, the images are few and come from one source, RRR localized the boxes better on Grad-CAM++ (60.1\% vs.\ 45.3\%), and the box PG mostly describes meningiomas.

\subsection{Secondary analyses: abstention and CPU deployment}
\label{sec:res-uq}

Calibration behaved as expected. Temperature scaling brought every model to an ECE of about 3\%. It helped RRR (from 11.15\%) and the Deep Ensemble but slightly raised the ECE of the four other single models, whose label smoothing already tempers their confidence. Split conformal prediction met its 95\% target with 1.01--1.04 labels per set.

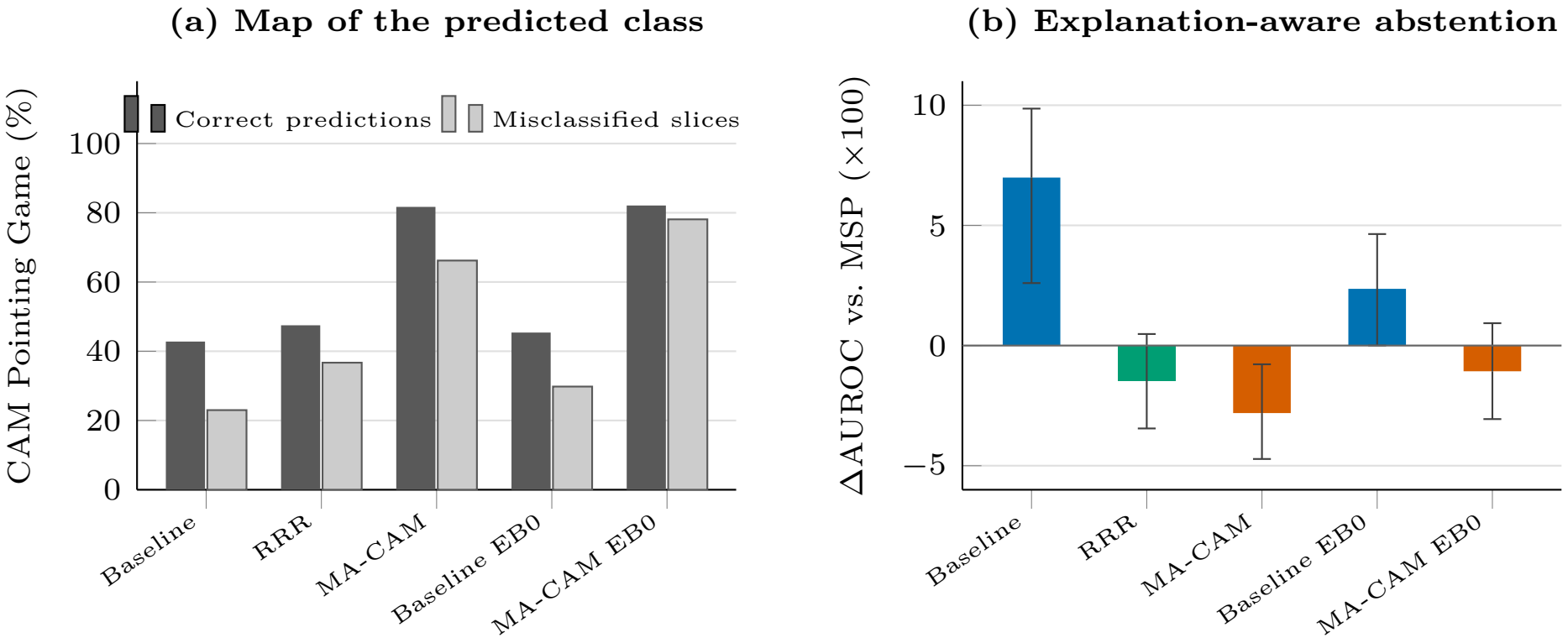
\begin{figure}[t]
\centering
\begin{tikzpicture}
\pgfplotsset{
  rel/.style={
    width=6.3cm, height=4.8cm,
    xmin=-0.6, xmax=4.6, xtick={0,...,4},
    xticklabels={Baseline, RRR, \macam{}, Baseline EB0, \macam{} EB0},
    x tick label style={rotate=35, anchor=east, font=\tiny},
    tick label style={font=\scriptsize}, label style={font=\scriptsize}, title style={font=\scriptsize\bfseries},
    ymajorgrids, grid style={black!12},
    axis x line*=bottom, axis y line*=left}}
\begin{axis}[rel, title={(a) Map of the predicted class}, ylabel={CAM Pointing Game (\%)}, ymin=0, ymax=118,
    ytick={0,20,...,100}, ybar, bar width=0.34,
    legend style={font=\tiny, draw=none, fill=none, at={(0.5,0.99)}, anchor=north, legend columns=2},
    legend cell align=left]
  \addplot[fill=black!65, draw=none, bar shift=-0.18] coordinates {(0,42.8) (1,47.5) (2,81.7) (3,45.4) (4,82.1)};
  \addplot[fill=black!20, draw=black!65, bar shift=0.18] coordinates {(0,23.0) (1,36.7) (2,66.2) (3,29.8) (4,78.1)};
  \legend{Correct predictions, Misclassified slices}
\end{axis}
\begin{axis}[rel, xshift=6.5cm, title={(b) Explanation-aware abstention}, ylabel={$\Delta$AUROC vs.\ MSP ($\times100$)},
    ymin=-6, ymax=11, ybar, bar width=0.5, bar shift=0pt,
    error bars/y dir=both, error bars/y explicit, error bars/error bar style={black!75}]
  \addplot[fill=cbase, draw=none] coordinates {(0,6.99) += (0,2.87) -= (0,4.39) (3,2.36) += (0,2.28) -= (0,2.36)};
  \addplot[fill=crrr, draw=none] coordinates {(1,-1.48) += (0,1.96) -= (0,1.97)};
  \addplot[fill=cmacam, draw=none] coordinates {(2,-2.81) += (0,2.03) -= (0,1.91) (4,-1.07) += (0,2.00) -= (0,1.99)};
  \draw[black!60] (axis cs:-0.6,0) -- (axis cs:4.6,0);
\end{axis}
\end{tikzpicture}
\caption{Why explanation features help the Baseline but not \macam{} (RTX~4090; MobileNetV3-Large unless marked EB0 for EfficientNet-B0; post hoc). (a) Pointing Game of the CAM of the predicted class, the map a reader sees, on correctly and wrongly classified test slices (5 folds\,$\times$\,3 seeds). The aligned map points at the tumor even when the class is wrong. (b) Failure-detection AUROC of the explanation-aware score minus that of MSP, with test slices of all folds pooled and risk models cross-fitted by PID root; bars: 95\% patient-cluster intervals.}
\label{fig:reliability}
\end{figure}

Explanation features did not help abstention (RQ3). The explanation-aware score detected failures less well than MSP for every model, significantly for both \macam{} models (AUROC 0.761 vs.\ 0.825 and 0.709 vs.\ 0.775), and no alternative score, Monte Carlo dropout included, outperformed MSP. A calibration split holds only 17 failures on average, which is little for fitting a model with eight features. We therefore pooled the test slices of all folds (151--199 failures per model and seed) and cross-fitted the risk models by PID root (Fig.~\ref{fig:reliability}b). With this larger sample, explanation features did help the Baselines ($+0.070$ AUROC, 95\% CI 0.026--0.099, for MobileNetV3-Large and $+0.024$ for EfficientNet-B0), but still not \macam{} ($-0.028$, CI $-0.047$ to $-0.008$, and $-0.011$).

Figure~\ref{fig:reliability}a explains this asymmetry. On misclassified slices, the predicted-class map of \macam{} still pointed at the tumor in 66.2\% of the cases (EfficientNet-B0: 78.1\%), against 23.0\% for the Baseline. An aligned map shows where the model looked, not whether it was right, so its shape carries little information about errors.

The 2\% risk target could not be guaranteed. The plug-in threshold exceeded the target on the test folds in 40--80\% of the runs of each model, a winner's-curse effect of a threshold chosen on a small calibration set. Learn-then-Test certified a threshold in only one of 80 runs, because one fold offers about 360 calibration slices, and that run reached a test risk of 6.1\%. Both guarantees also treat correlated slices of one patient as exchangeable.

\begin{figure}[t]
\centering
\begin{tikzpicture}
\pgfplotsset{
  cpu/.style={
    width=6.1cm, height=4.6cm,
    xlabel={End-to-end p50 latency, 4 threads (ms)},
    xmin=10, xmax=56,
    tick label style={font=\scriptsize}, label style={font=\scriptsize}, title style={font=\scriptsize\bfseries},
    grid=major, grid style={black!12},
    axis x line*=bottom, axis y line*=left,
    nodes near coords, point meta=explicit symbolic,
    every node near coord/.append style={font=\tiny, black!75}}}
\begin{axis}[cpu, title={(a) Accuracy}, ylabel={Slice Macro-F1 (\%)}, ymin=82, ymax=97]
  \addplot[only marks, mark=*, mark size=1.8pt, cbase, every node near coord/.append style={anchor=south}] coordinates {
    (40.6,94.18)[R50] (50.8,94.08)[CNX] (19.1,93.90)[] (15.8,92.70)[] (16.0,92.50)[]};
  \addplot[only marks, mark=o, mark size=1.8pt, cbase, every node near coord/.append style={anchor=north}] coordinates {
    (25.1,93.90)[] (37.9,93.53)[] (21.8,83.15)[EB0 INT8] (17.8,90.88)[MN INT8] (16.1,92.11)[]};
  \addplot[only marks, mark=*, mark size=2.2pt, cmacam] coordinates {(14.8,93.58)[]};
  \addplot[only marks, mark=o, mark size=2.2pt, cmacam] coordinates {(16.8,92.54)[]};
  \node[font=\tiny, text=cmacam, anchor=south west] at (axis cs:11,94.4) {\macam{}};
\end{axis}
\begin{axis}[cpu, xshift=6.5cm, title={(b) Localization}, ylabel={CAM Pointing Game (\%)}, ymin=0, ymax=95]
  \addplot[only marks, mark=*, mark size=1.8pt, cbase, every node near coord/.append style={anchor=south west}] coordinates {
    (40.6,35.7)[R50] (50.8,14.7)[CNX] (19.1,44.0)[] (15.8,41.0)[] (16.0,41.8)[]};
  \addplot[only marks, mark=o, mark size=1.8pt, cbase] coordinates {
    (25.1,35.6)[] (37.9,16.0)[] (21.8,37.8)[] (17.8,40.5)[] (16.1,40.4)[]};
  \addplot[only marks, mark=*, mark size=2.2pt, cmacam] coordinates {(14.8,81.9)[]};
  \addplot[only marks, mark=o, mark size=2.2pt, cmacam] coordinates {(16.8,79.2)[]};
  \node[font=\tiny, text=cmacam, anchor=west] at (axis cs:19,81.9) {\macam{}};
  \node[font=\tiny, text=black!75, anchor=south] at (axis cs:18,46) {EB0, MN, SN};
\end{axis}
\end{tikzpicture}
\caption{CPU deployment (Intel Core i9-14900HX laptop, ONNX Runtime, batch 1). Filled markers: FP32; open markers: INT8 (ConvNeXt-Tiny with all operators quantized). Blue: baselines (R50 ResNet-50, CNX ConvNeXt-Tiny, EB0 EfficientNet-B0, MN MobileNetV3-Large, SN ShuffleNetV2; the unlabeled cluster at 15--22\,ms holds the three small baselines); vermilion: \macam{}. Latency covers preprocessing, network, CAM and abstention.}
\label{fig:cpu}
\end{figure}
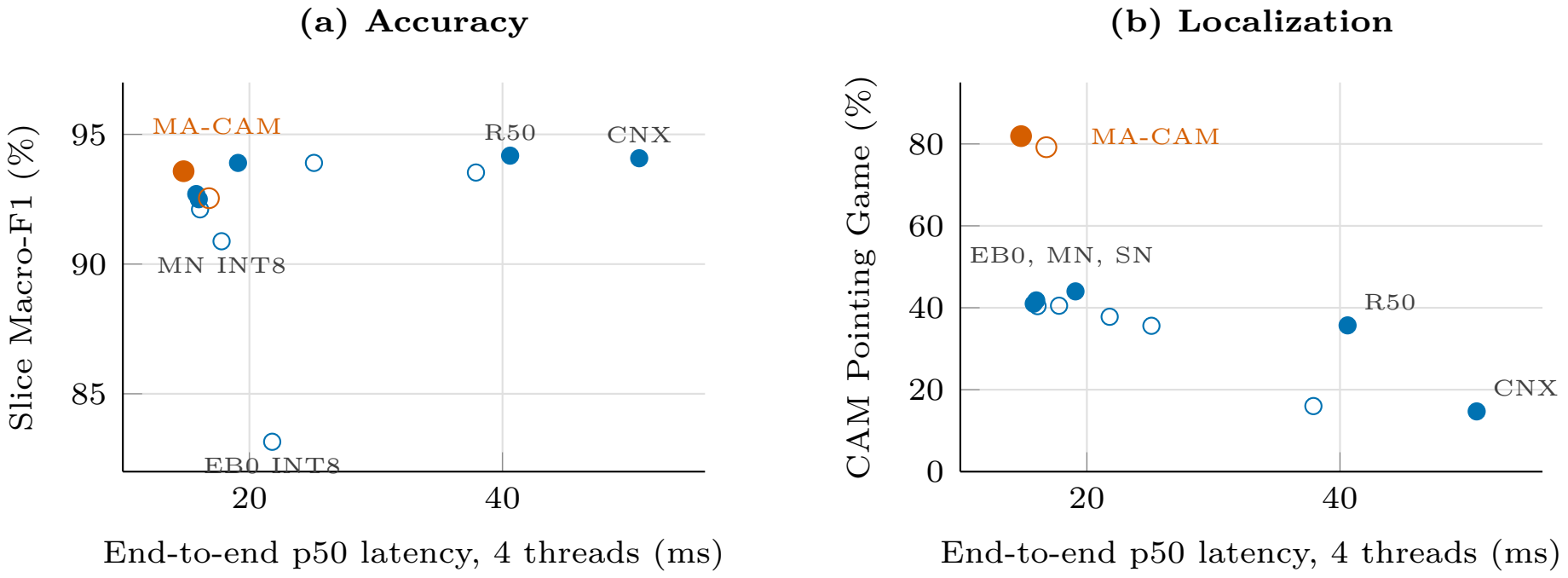

On the CPU (RQ4), \macam{} adds no inference cost, because its CAM is a by-product of the forward pass (Fig.~\ref{fig:cpu}). On a laptop with an Intel Core i9-14900HX (four pinned performance cores, ONNX Runtime, batch 1), the pipeline from a raw $512\times512$ slice to the prediction, the CAM and the abstention decision took 14.8\,ms (median) with four threads and 18.7\,ms with one, with 195\,MB of memory. Preprocessing took 83\% of this time. FP16 changed neither accuracy nor latency. INT8 cost \macam{} 1.04\pp{} of Macro-F1, above the 0.5\pp{} tolerance, without a speed-up, so RQ4 is only partly met. With the selected recipes, INT8 was clearly faster only for ResNet-50, and it cost EfficientNet-B0 more than 10\pp{} of Macro-F1. Every Baseline of similar latency scored at most 44.0\% PG. These timings hold for this laptop and should not be extrapolated to low-end clinical hardware.

\section{Discussion}
\label{sec:discussion}

\subsection{What the alignment changes, and what it does not}

The main metric is partly circular, because \macam{} is trained to place CAM energy inside the mask and is then scored by where the CAM peaks. The reference maps bound this metric from both sides (prior 33.0\%, ceiling 95.1\%), so the 42.4\% of the Baseline says more about the Baseline's maps than the 80.6\% of \macam{} says about the model. Four results are free of this circularity. Integrated Gradients never sees the trained head; the external boxes were drawn by other annotators on other images; the shifted-mask control trains the same loss on a wrong target; and the rim deletion measures the prediction rather than the map.

The localization effect is large and stable. It held on three backbones, two fold schemes, three and ten seeds, two GPUs and two training recipes, and it appeared in Integrated Gradients as well as in the CAM. The ablation shows that the alignment term alone produces it. Most of the gain came from pituitary tumors and gliomas, for which the Baseline maps often pointed at the wrong structure.

Whether the model changed for the better is less clear. Attribution constraints mainly improve plausibility\cite{dembinsky2026right}, and corrected attributions need not generalize better\cite{viviano2021saliency}. Our in-distribution Macro-F1 fits this pattern: it was non-inferior, not better. Out of distribution, accuracy rose by 3.9--6.9\pp{} on three backbones, for meningiomas and gliomas alike; this is our only indication of improved robustness.

The tumor-core deletion is the counterweight to this result. \macam{} did not depend much more on the tumor itself than the Baseline did, and both models stayed 83--85\% accurate without it. This cannot be explained by the other class maps ignoring the tumor, because the contrastive map kept most of the gain. A more likely explanation is that the context outside the tumor, including the peritumoral tissue and the anatomical location, predicts the class well on this dataset. We therefore read \macam{} as a change in where the network looks, consistent with better robustness in one small post-hoc test, and not as evidence that it reasons like a radiologist.

Two details of the method deserve comment. Simpler variants matched A3 in PG, so the auxiliary head can be dropped in practice; the dilation, however, doubled the reliance on the peritumoral rim. A2 and A3 thus agree on where the map points but not entirely on what the model uses, and whether peritumoral tissue is a legitimate cue or a shortcut cannot be decided with these data. In addition, the gain on Grad-CAM++ was smaller and not significant on ResNet-50. A possible reason is that the loss reaches the intermediate stages only through the frozen auxiliary weights, but we have not tested this.

\subsection{Relation to prior work}

The loss is not new. Penalizing attribution mass outside an annotated region underlies RRR, GAIN and Grad-CAM supervision\cite{ross2017right,li2018tell,figueroa2022interpretable}, and Eq.~(\ref{eq:align}) is the Energy loss of Rao et~al.\cite{rao2023studying} applied to the CAM. Rao et~al.\ also tested bounding boxes and small annotation budgets on natural images. Our experiments ask the same questions on brain MRI, with a patient-wise protocol and stronger controls, and the answers point in the same direction. The contribution of this study therefore lies in these controls and in the leakage audit rather than in the loss.

Akter et~al.\ reported 96.8\% slice and 98.3\% patient accuracy with a mask-supervised ResNet-50\cite{akter2026tumour}, and Asiri et~al.\ 99.4\% patient accuracy with a compact CNN\cite{asiri2026brain}. Our models reach 94--95\% Macro-F1 and 94.7--97.0\% patient accuracy under one untuned recipe, which was chosen so that paired differences isolate the effect of the loss. Because training recipes alone move accuracy by several points\cite{akter2026tumour}, we make no claim of higher accuracy than these studies.

Both studies caution against reading the maps of segmentation-based models. In TG-SSPANet, the Grad-CAM++ hit rate follows from the decoder by construction\cite{akter2026tumour}. In our control, a decoder trained on the same masks raised the PG of the classifier's own CAM by 19\pp{}, whereas \macam{} raised it by 36\pp{}. Supervising the explanation itself is therefore more direct, at least for that explanation; on Grad-CAM++ the two approaches did not differ.

\subsection{Annotation cost}

Pixel masks are the main obstacle to explanation-guided training on clinical data, and the budget experiments lower this obstacle considerably. The shortfalls of 3.5 and 1.2\pp{} with masks for 10\% and 25\% of the patients are significant but small next to a gain of 36\pp{}.

The box result is partly a property of the coarse map: at $8\times8$ resolution, a box is nearly as good a target as the mask. Whether this holds for finer maps, other datasets or 3D models has not been tested. The nested design and the shifted-mask control nevertheless turn the budget result into a measured dose--response relation rather than an anecdote.

\subsection{Negative results}

Four pre-specified expectations were not met. The tumor-core deletion missed its 10\pp{} criterion, and the deletion and insertion curves did not favor \macam{}. Explanation features did not improve abstention. With failures pooled over folds they did help the Baselines, so part of the original failure was due to the small calibration sample; for \macam{}, however, they still did not help. Aligning the map and using its shape as an error signal thus work against each other: the more reliably a map points at the tumor, the less it reveals about whether the prediction is correct.

The 2\% risk target could not be guaranteed with one fold of calibration data, neither by the plug-in threshold nor by Learn-then-Test. Finally, INT8 conversion cost \macam{} more than the 0.5\pp{} tolerance, so FP32 or FP16 remain the recommended formats on a CPU.

\subsection{Lessons on leakage}

This study encountered leakage twice\cite{kapoor2023leakage}. Within Figshare, PID roots link identifiers that look distinct, and grouping by root lowered Baseline Macro-F1 by half a point. Across datasets, popular Kaggle collections contain flipped copies of most Figshare tumor slices, which perceptual hashes miss. Because horizontal flipping is a standard augmentation, a flipped copy of a training slice is effectively a training image, and an external test that contains such copies overstates generalization.

The box collection was built from the Nickparvar images, so the two are not independent tests, and our external conclusions rest on 373 images from one source.

\subsection{Practical recommendations}

The results suggest five recommendations for studies that train or evaluate explanation-guided classifiers on brain MRI. First, split by patient and, where identifiers can be linked, by groups of related identifiers such as PID roots. Second, report localization against chance, a class-location prior and the ceiling of the map resolution, because a raw PG of 40\% may be only slightly better than a prior. Third, if masks are expensive, annotate a quarter of the patients or draw bounding boxes; with an $8\times8$ CAM, both retained almost all of the benefit of full masks in our experiments. Fourth, support claims about faithfulness with deletions that have matched controls, and do not treat a well-localized map as evidence of correct reasoning or as a reliability signal. Fifth, before using a public collection as an external test, compare it with the training data in both orientations.

\subsection{Limitations}

The study uses one dataset of 2D slices from 233 patients, and the external test is small, imbalanced, mixed in sequence and drawn from one source. Several analyses were added after the main results: the external test, the reference maps, the equivalence tests, the predicted-class and contrastive maps, the deletions for A2, the pooled abstention analysis and Learn-then-Test. The NI margin of the main comparison was declared after Phase~2, and the analysis plan is internal rather than publicly registered.

Exact results depend on the GPU and the software stack, so the experiments of each GPU are compared only internally. Whether PID roots identify one patient is unconfirmed. $\lambda$ and $r$ were selected on one fold and seed with a rule that scores the CAM, and RRR is the only other explanation-guided method we compared; GAIN, Grad-CAM guidance, segment-then-classify and tumor-crop pipelines were not run. Faithfulness was tested without retraining, clinical usefulness was not assessed with radiologists, and latency was measured on a high-end laptop CPU.

\section{Conclusion}
\label{sec:conclusion}

Mask-Aligned CAM trains the explanation that a CAM classifier already produces. Under a patient-wise protocol, it roughly doubled the share of slices whose map points at the tumor, from just above a class-location prior to 85\% of what an $8\times8$ map can reach, with non-inferior accuracy across backbones, seeds, GPUs and training recipes. It needs few annotations: masks for 10--25\% of the patients recovered 90--97\% of the gain, bounding boxes all of it, and misplaced masks reversed it.

The behavioral evidence is weaker. Aligned models relied more on the peritumoral region and were more accurate on a small leakage-free external set, but deleting the tumor core hurt them only slightly more than the Baseline, and explanation features did not improve their abstention, because an aligned map points at the tumor whether or not the prediction is right. We also found that most hash-filtered tumor images of a widely used Kaggle collection are flipped copies of Figshare slices.

Future work should test the annotation-efficiency result on other datasets, finer maps and 3D models, compare \macam{} with other explanation-guided losses under one recipe, and ask radiologists whether aligned maps change clinical decisions.

\section*{Data Availability}

The Figshare brain tumor dataset is publicly available at \url{https://doi.org/10.6084/m9.figshare.1512427}. The two external sets are public Kaggle datasets\cite{nickparvar_brain_tumor_mri,sorourmri}; their leakage-free subsets are defined by the overlap audit described in Secs.~\ref{sec:ext-methods} and \ref{sec:external}, and the list of leakage-free images is released with the code.

\section*{Ethics Statement}

This study used only publicly available, de-identified datasets. No new data were collected from human participants, and no ethical approval or informed consent was required.

\section*{Code Availability}

The code for preprocessing, training, evaluation, statistical analysis and CPU deployment, together with the fold assignments and the overlap-audit results, is available at \url{https://github.com/AnhVH-FPT/MA-CAM}. The repository also holds, as CSV files, every statistical test of the paper and the complete tables of the post-hoc analyses (exclusion flow, non-inferiority sensitivity, equivalence tests, box and mask targets, external results by class, predicted-class and contrastive maps, deletions for A2, cross-fitted abstention, Learn-then-Test and CPU latency).

\section*{Funding}

This research received no external funding.

\section*{Conflict of Interest}

The author declares no conflict of interest.

\bibliographystyle{ws-vjcs}
\bibliography{references}

\end{document}